\documentclass[10pt,twocolumn,letterpaper]{article}

\usepackage[pagenumbers]{cvpr} 

\newif\ifshowcomments
\showcommentstrue  

\ifshowcomments
    \newcommand{\todo}[1]{{\color{red}#1}}
    \newcommand{\nico}[1]{{\color{blue}#1}}
    \newcommand{\ms}[1]{{\color{yellow}#1}}
    \newcommand{\shirley}[1]{{\color{purple}#1}}
\else
    \newcommand{\todo}[1]{}
    \newcommand{\nico}[1]{}
    \newcommand{\ms}[1]{}
    \newcommand{\shirley}[1]{}
\fi

\AtEndPreamble{
\crefname{algorithm}{Alg.}{Algs.}
\Crefname{algocf}{Algorithm}{Algorithms}
\crefname{section}{Sec.}{Secs.}
\Crefname{section}{Section}{Sections}
\crefname{table}{Tab.}{Tabs.}
\Crefname{table}{Table}{Tables}
\crefname{figure}{Fig.}{Figs.}
\Crefname{figure}{Figure}{Figures}
\crefname{equation}{Eq.}{Eqs.}
\Crefname{equation}{Equation}{Equations}
\crefname{appendix}{Appx.}{Appxs.}
\Crefname{appendix}{Appendix}{Appendices}
\crefname{promptlisting}{Listing}{Listings}
\Crefname{promptlisting}{Listing}{Listings}
}

\def\ourmethod{ARC3D\xspace}

\def\specs{\texttt{specs}\xspace}
\def\recipe{\texttt{recipe}\xspace}

\usepackage{booktabs}
\usepackage{graphicx}
\usepackage{multirow}
\usepackage{tabularx}
\usepackage{siunitx}
\usepackage{listings}
\newcolumntype{Y}{>{\raggedright\arraybackslash}X}

\usepackage[most]{tcolorbox}
\newtcolorbox{promptbox}{colback=gray!6, colframe=gray!50, boxrule=0.4pt, arc=2pt,
  left=6pt, right=6pt, top=4pt, bottom=4pt, fontupper=\small\ttfamily}

\usepackage{caption}
\DeclareCaptionType[fileext=lol,placement=t]{promptlisting}[Listing][List of Listings]

\usepackage{xr-hyper}

\definecolor{cvprblue}{rgb}{0.21,0.49,0.74}
\usepackage[pagebackref,breaklinks,colorlinks,allcolors=cvprblue]{hyperref}

\def\confName{CVPR}
\def\confYear{2027}

\title{ARC3D: \underline{A}gentic \underline{R}econstruction of \underline{C}omplete and Decomposable \underline{3D} Environments}

\author{Nicol\'{a}s Ugrinovic \quad Xiaoxuan Ma \quad Takaaki Shiratori \quad Kris Kitani\\
Carnegie Mellon University
}

\begin{document}

\twocolumn[{%
\renewcommand\twocolumn[1][]{#1}%
\maketitle
\vspace{-3em}
\begin{center}
\centering
\includegraphics[width=0.97\textwidth]{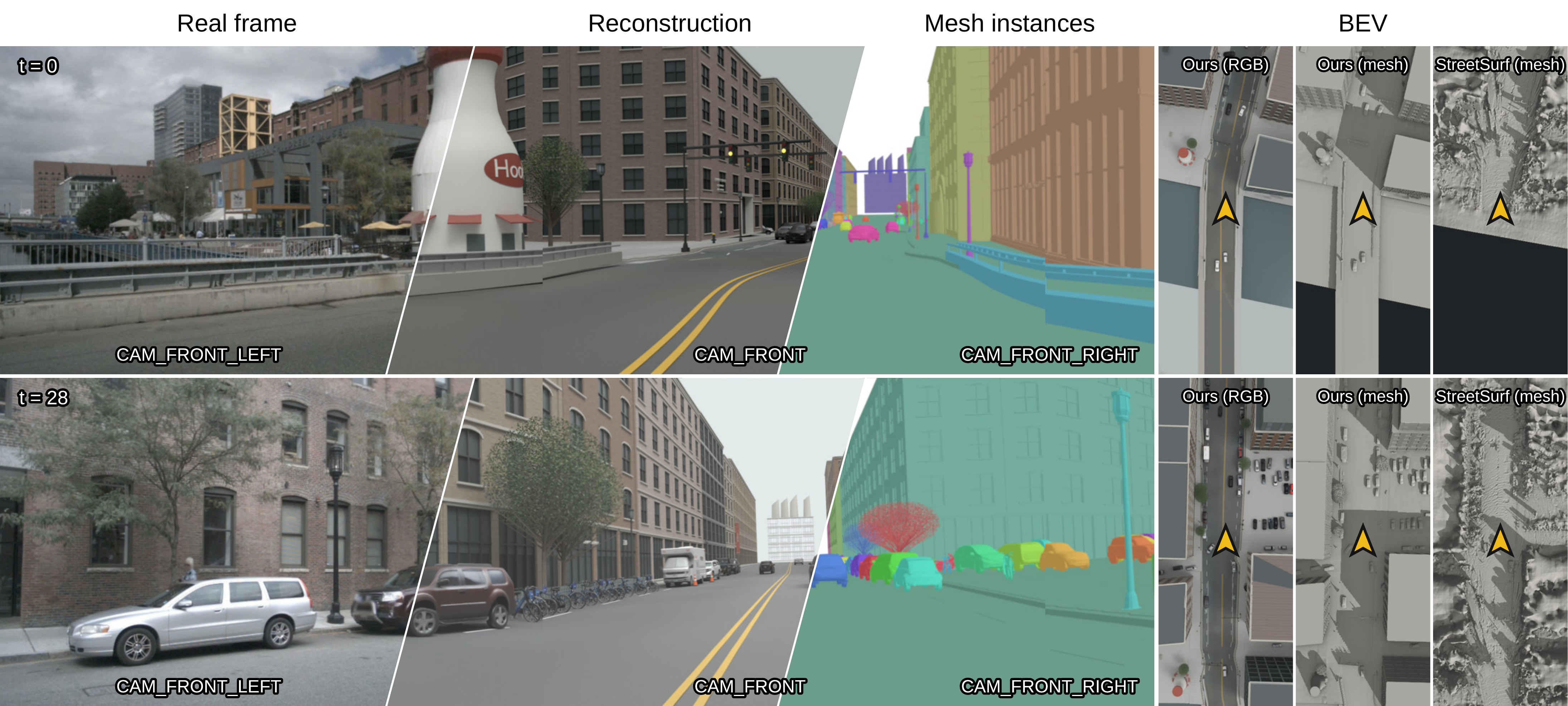}
\captionof{figure}{\textbf{Complete and decomposable driving scene reconstruction.} From multi-view videos and LiDAR, \ourmethod reconstructs every object as a distinct mesh with complete geometry. Our reconstruction aligns with the input frames across cameras and provides instance-level meshes. Visualization from BEV shows that our method leads to more complete geometry compared to prior work~\cite{guo2023streetsurf}.}
\label{fig:teaser}
\end{center}
}]

\begin{abstract}
Reconstructing an outdoor driving scene requires assembling partially observed buildings, vehicles, and street objects into a coherent 3D world. We propose \ourmethod, in which an LLM agent reconstructs such scenes from multi-view video and LiDAR as scene models that are complete, with geometry extending beyond the visible surfaces, and decomposable into separate object instances. Our key contribution is an agentic harness (\ie a controller) that runs an LLM agent in a build--audit--fix loop, using a toolkit of predefined tools and a parametric scene representation, in which each object is described by a specification: a short list of values that determine its shape and placement. To build the scene, the agent measures each object with these tools (\eg a vehicle's height from LiDAR) and writes the values into its specification, which a deterministic builder converts into a separate mesh. Because each mesh is generated in full from these values rather than fitted to the visible surfaces, it includes unobserved parts (\eg building's roof and rear). The scene is then audited by explicit checks that detect physical errors, such as floating vehicles, and mismatches with the input frames. Finally, the agent fixes the failing objects by adjusting their specifications, and the loop repeats until all checks are passed or an iteration budget is exhausted. This results in scene models that are complete and decomposable. To evaluate completeness despite the lack of complete geometric ground truth, we augment nuScenes and KITTI-360 with building layouts from open map data. Experiments on these datasets and SS3DM show that \ourmethod recovers more complete geometry than existing reconstruction methods and, compared to a general-purpose coding agent, places objects more plausibly and aligns better with the input frames.   Project page: \url{https://nicolasugrinovic.github.io/ARC3D/}

\end{abstract}    
\section{Introduction}
\label{sec:intro}

Reconstructing an outdoor driving scene requires assembling partially observed buildings, vehicles, and street objects into a coherent 3D world. Given calibrated multi-view video, LiDAR, and camera poses, we aim to reconstruct a scene that is \emph{complete}, with geometry beyond the visible surfaces, and \emph{decomposable} into separate object instances, while agreeing with the observations and satisfying physical constraints, such as vehicles resting on the road. To this end, we introduce \ourmethod, in which an LLM agent coordinates specialized vision and geometry tools to build and refine the scene object by object (\cref{fig:teaser}).

A \textbf{complete} scene model must include plausible geometry for the parts of objects that the observations do not reveal (\ie amodal reconstruction~\cite{wu2025amodal3r}). In driving scenes, images and LiDAR may densely cover a building's facade, while its roof and rear remain unseen. Existing driving-scene methods fit the scene to these measurements~\cite{guo2023streetsurf,liu2025gssdf,ma2025beziergs,chen2025omnire,zhou2024hugs,zhou2024drivinggaussian}, recovering accurate geometry where observed but leaving hidden regions empty (\cref{fig:teaser}). Completing these regions requires knowledge of object structure beyond the measurements, and the result is a plausible estimate rather than the true hidden shape. Generative 3D models learn such knowledge~\cite{chen2026sam3d,xiang2025trellis,xiang2026trellis2}, but are trained mostly on small, isolated objects and transfer poorly to large, partially observed structures such as buildings. 
\ourmethod instead completes each object from its measured parts and the agent's knowledge of how such objects are built, \eg adding a roof and rear to an observed facade.

A \textbf{decomposable} scene represents buildings, vehicles, and street elements as individual objects whose geometry and placement can be refined separately. Objects are a natural unit for describing the world and convenient variables for optimization: a vehicle has a position, orientation, and dimensions that can be checked against the road and nearby objects. Some driving-scene methods reconstruct a single fused surface~\cite{guo2023streetsurf,liu2025gssdf,ma2025beziergs}, which offers no such variables. Others separate moving actors from a static background~\cite{chen2025omnire,zhou2024hugs,zhou2024drivinggaussian}, but buildings and street elements remain fused, and actors are represented by 3D Gaussians that lack a well-defined surface for checking contact or intersection. 
\ourmethod instead reconstructs every object, including static ones such as buildings and street elements, as a separate mesh with a well-defined surface and an explicit position, orientation, and dimensions, making such checks possible.

Building such a scene from sparse observations involves deciding what objects are present, which measurements to obtain, and how to resolve inconsistencies between them. For example, one must recognize a partially occluded shape as a parked car, measure the street height from LiDAR, and lower a car that floats above the road. Such a sequence of decisions draw on common-sense knowledge about objects in 3D space, which LLM agents have shown to possess~\cite{zhou2026articraft,xia2026sage,yin2026viga,aha3d,huang2026literealityagent,li2026legoanything}. Prior methods target individual objects, bounded indoor scenes, or single images, and often compose scenes from retrieved assets that match the observations. In contrast, our agent makes a sequence of decisions for reconstructing large outdoor scenes captured in multi-view video, using specialized tools to measure and fit geometry, grounding its process in observations (\eg, video, LIDAR).

Given a set of observations, \ourmethod first identifies the scene objects (\eg, cars, bulding, trees, \etc.) and estimates their geometry and placement using a \emph{\textbf{toolkit}} of specialized perception, measurement, and modeling operations (\cref{fig:overview}). 
The agent then writes a \emph{\textbf{specification}} for each object: a short list of values that determine its shape and placement. For a building, for example, these are its footprint, height, and facade appearance; for a vehicle, its position, orientation, and size.
A deterministic \emph{\textbf{builder}} converts the specifications into separate object meshes, 
so the agent only estimates these values and never writes the code that creates the meshes.
The assembled scene is \emph{\textbf{audited}} by checks on geometry and placement, such as road contact and object overlap, and by comparing rendered previews with the input frames. 
The agent then \emph{\textbf{fixes}} each object that fails a check by adjusting the values in its specification, \eg reducing the footprint of a building that overlaps its neighbor. A \emph{\textbf{harness}}, \ie a controller that runs the agent and its tools, repeats this \textbf{\emph{build--audit--fix}} loop until all checks pass or the iteration budget is exhausted.

We evaluate on nuScenes, KITTI-360, and SS3DM in terms of building layout coverage, physical plausibility, and agreement with the input images. Since these datasets provide no ground truth for the unobserved parts of buildings, we augment nuScenes and KITTI-360 with footprints and heights from open map data~\cite{boston2026buildings,lgl2025lod2}. Across all datasets, \ourmethod achieves the best F-Score and Chamfer distance, with height errors close to the lowest. Methods that fit the observations directly attain higher precision on observed surfaces and better background alignment, but recover less of the scene. Compared to a general-purpose coding agent~\cite{openai2026gpt6astra} without our toolkit and harness, \ourmethod places objects more accurately, produces more detailed geometry, and aligns better with the input frames. 
Ablations show that the toolkit grounds object dimensions in measurements, whereas the refinement loop mainly reduces physical errors and improves image alignment.
In summary, our contributions are:
\begin{itemize}
\item A hybrid reconstruction framework in which an LLM agent coordinates specialized vision and geometry tools through structured object specifications, yielding complete and decomposable driving scenes.
\item A build--audit--fix procedure that refines object geometry and placement using measurements, explicit physical checks, and comparison with the input frames.
\item Building-layout references for nuScenes and KITTI-360 derived from open map data, which enable evaluating building extents beyond the observed surfaces.
\end{itemize}

\section{Related works}
\label{sec:related}

\noindent\textbf{3D reconstruction of driving scenes.}
Driving-scene reconstruction methods fall into three families. \textit{Neural rendering} methods~\cite{ost2021nsg,rematas2022urf,tancik2022blocknerf,xie2023snerf,turki2023suds,yang2023unisim,guo2023streetsurf,tonderski2024neurad,yang2024emernerf,djeghim2025viineus,wang2026jneus} model the scene as an implicit field, yielding smooth surfaces but a single mesh without separate instances. \textit{Gaussian splatting} methods~\cite{yan2024streetgaussians,zhou2024drivinggaussian,zhou2024hugs,fischer2024dgf,peng2025desiregs,ma2025beziergs,chen2025omnire,hess2025splatad,khan2025autosplat,chen2025dggt,yang2025storm,chen2023pvg,huang2026s3gaussian} achieve photorealistic novel views and can separate object instances, but optimize for appearance, so clean surfaces are hard to recover. \textit{Surface-oriented Gaussian} methods~\cite{jiang2024ligs,liu2025gssdf} recover more accurate meshes, yet still as a single surface. All three recover only what is observed, leaving unseen regions incomplete. In contrast, our LLM agent reconstructs each object as a complete, separate mesh grounded in image and LiDAR measurements, including regions never observed.

\vspace{-1mm}
\medskip
\noindent\textbf{Amodal reconstruction}
\textit{Amodal} scene reconstruction aims to recover the complete geometry of every object, including its occluded or unobserved parts, as separate instances that together compose the scene. 
Methods in this line~\cite{nie2020total3d,zhou2024dpa,ardelean2025gen3dsr,huang2025midi,ni2025dprecon,yao2025cast,wu2025amodal3r,li2026mvsam3d}
complete partially observed objects by leveraging 3D generative priors such as \cite{xiang2025trellis,xiang2026trellis2,chen2026sam3d,li2025triposg,zhao2025hunyuan3d,li2026pixal3d}, but mostly target individual objects or indoor scenes. Mira-Scene~\cite{sun2026mirascene} improves layout estimation, enabling the reconstruction of entire scenes, but is limited to a single view. Inspired by these works, we aim to bring amodal reconstruction to large outdoor driving scenes, fully recovering each object from multi-view videos and LiDAR.
\vspace{-3mm}

\medskip
\noindent\textbf{Agentic systems.}
Recent 3D modeling methods use LLM- or VLM-based agents that write and iteratively refine programs executed in a graphics engine or simulator, building either individual objects~\cite{zhou2026articraft} or entire scenes~\cite{yin2026viga,aha3d,huang2026literealityagent}. Since their output is an explicit program, the resulting scenes are compact, instance-level, and editable. However, these methods are limited to objects, single images~\cite{li2026legoanything}, or bounded indoor scenes, and often compose scenes from retrieved or procedural assets that only loosely match the observations. In contrast, our agent is grounded in multi-view images and LiDAR and iteratively refines them against the observations, extending agentic reconstruction to large outdoor driving scenes.

\section{Method}
\label{sec:method}

\begin{figure*}[t]
\centering
\includegraphics[width=\textwidth]{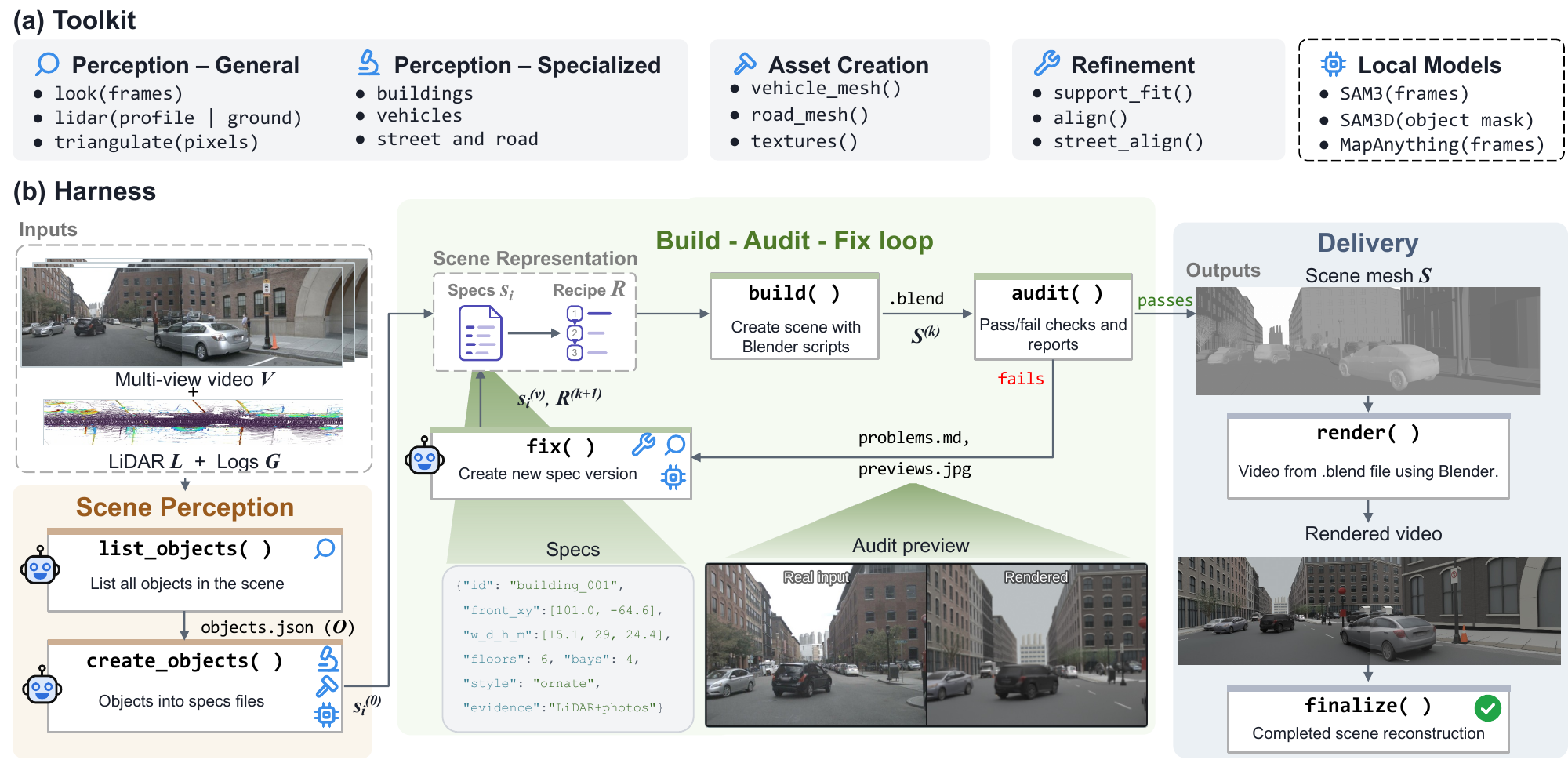}
\vspace{-9mm}
\caption{\textbf{Method overview.} (a) The \textbf{toolkit} (\cref{sec:method:toolkit}) provides reusable functions for perception, asset creation, and refinement, backed by local models. (b) The \textbf{harness} (\cref{sec:method:harness}) takes video $V$, LiDAR $L$, and logs $G$ as input. In \emph{scene perception}, the agent lists all objects $O$ and writes their initial specs (\cref{sec:method:repr}). In the \emph{build--audit--fix loop}, the specs and recipe $R$ are built into a Blender scene and audited; on failure, the agent fixes the specs using the reports and previews. Once all checks pass, \emph{delivery} renders and packages the final scene.}
\label{fig:overview}
\end{figure*}
Given a multi-view RGB video $V$ of a large urban scene, LiDAR scans $L$, and on-device logs $G$ (ego poses and camera calibration), our goal is to reconstruct the scene $S$ as a set of distinct object instances $O = \{O_i\}$ (\eg buildings, vehicles, street objects), each with complete geometry, rather than a single monolithic mesh or point cloud. \cref{fig:overview} illustrates our agentic framework, which consists of three components. First, a parametric \textbf{scene representation} (\cref{sec:method:repr}) lets the agent specify each object's layout, geometry, and appearance without handling how the meshes are built.
Second, a \textbf{toolkit} (\cref{sec:method:toolkit}) provides the agent with tools to perceive, create assets, and refine the scene. 
Third, a \textbf{harness} (\cref{sec:method:harness}) 
that drives the agent through a build–audit–fix loop resulting in a scene with complete and decomposable geometry while preserving visual consistency. 

\subsection{Scene Representation}
\label{sec:method:repr}

Building on the observation that the complete geometry of many driving-scene objects can be largely determined by a small set of measurable parameters, we represent the scene through such parameters rather than through raw geometry. This also decouples \emph{what} the scene contains from \emph{how} it is built: the scene is represented by per-object specification files (\specs) and a recipe file (\recipe) (see \cref{fig:overview}). Each spec $s_i$ describes an object $O_i$ by its parameters, \ie geometry, size, orientation, texture, and placement in the world frame, or by a reference to a complete mesh for objects that are hard to parametrize, such as vehicles. Since the builder generates each object in full from its spec, unobserved parts are completed as well, which yields amodal reconstruction by design. Specs are versioned: rather than overwriting a spec, every edit creates a new version $s_i^{(v)}$, so earlier states can be compared or restored. The recipe $R$ selects one version per object, defining the scene assembled in a given iteration. 
The agent only edits \specs and \recipe; a deterministic builder then converts them into a Blender scene, and the agent never writes Blender code directly. 
Mathematically, the recipe $R^{(k)}$ selects one version $v_i^{(k)}$ per object at iteration $k$, and a deterministic builder $\mathcal{B}$ assembles the corresponding scene:
\begin{equation}
    S^{(k)} = \mathcal{B}\big(R^{(k)}\big), \quad R^{(k)} = \big\{ s_i^{(v_i^{(k)})} \;\big|\; O_i \in O \big\}.
    \label{eq:build}
\end{equation}
This keeps the agent's reasoning at the level of scene semantics and restricts edits to a validated schema, on which the toolkit (\cref{sec:method:toolkit}) and harness (\cref{sec:method:harness}) operate.

\subsection{Toolkit}
\label{sec:method:toolkit}

An LLM agent can decide what a scene contains, but it struggles to read dense 3D data such as LiDAR directly and must rely on ad-hoc code, which is brittle (\cref{tab:ablation_components}).
We therefore provide the agent expert tools (see (a) in \cref{fig:overview}) for \textit{perception}, \textit{asset creation}, and \textit{refinement}.
Perception and asset creation are backed by locally deployed feed-forward models~\cite{carion2026sam3,chen2026sam3d,keetha2026mapanything} invoked as tools.

\paragraph{Perception.}
Perception tools turn the video $V$ and LiDAR $L$ into measurements that the agent writes into the specs. \emph{General} tools answer questions about any part of the scene: the agent can view the relevant frames, measure a height or slope from the LiDAR points in a region, or lift an image pixel to 3D. \emph{Specialized} tools return category-specific measurements for buildings, vehicles, and the street and ground, \eg building footprints and heights. Additional tools estimate the sky appearance and sun position so that rendered shadows are consistent.

\medskip
\noindent\textbf{Asset Creation.}
The builder generates most objects procedurally from their \specs; asset creation tools cover what procedural generation cannot. Vehicles are reconstructed from the input frames with SAM3D~\cite{chen2026sam3d}, then simplified, textured, and scaled to their measured dimensions, which yields more realistic vehicles than procedural models (\cref{fig:visual_ablation}). The road and ground surface is meshed directly from the LiDAR, and later also serves as the support surface for refinement. For procedural assets, mainly buildings, a texture tool generates small tileable images referenced in the specs.

\medskip
\noindent\textbf{Refinement.}
Unlike perception tools, refinement tools operate on the existing \specs and the built scene. These are meant to improve both an object's alignment with the input video frames and its physical plausibility when placed on the scene.
They fit an object's pose and size to its image masks and the reconstructed ground, constrained by the LiDAR points, for instance 
to align vehicles and street objects with their masks or rest a vehicle on the road. The agent writes the corrected values as a new \specs version and reruns these tools whenever the audit flags a related error (\cref{sec:method:harness}).
Please refer to Supp.~\cref{supp:method:tools} for the complete list of tools and their description. 

\medskip
\noindent\textbf{Local Models.}
Perception and asset creation tools are assisted by locally deployed feed-forward models. 
Some operations require special information or functionality that existing models can readily provide, and thus do not need to be carried out by the agent. The agent invokes these models through toolkit commands, only on the frames and/or objects it needs.
For example, a segmentation model segments anything the agent can name, such as sidewalks, medians, or traffic signs, which LiDAR does not separate. 
We refer to these models as \emph{local models}. Specifically, we use three models: SAM3~\cite{carion2026sam3} for segmentation; SAM3D~\cite{chen2026sam3d} reconstructs a textured vehicle mesh from a single view; and MapAnything~\cite{keetha2026mapanything} predicts metric depth where LiDAR has no returns.

\subsection{Harness} 
\label{sec:method:harness}
Given the inputs $V$, $L$, and $G$, the harness drives the agent from raw data to a delivered scene $S$ (see (b) in \cref{fig:overview}). It consists of three stages: (i) scene perception, (ii) the build–audit–fix loop, and (iii) delivery. The harness leverages the agent's capabilities where nuanced judgment is needed, namely perceiving, authoring, and fixing objects in the scene (\texttt{list\_objects}, \texttt{create\_objects}, and \texttt{fix}), and frees it from repetitive, deterministic tasks, \ie building the Blender scene, running the audit checks, and rendering the final output. At its core, the build–audit–fix loop iteratively corrects the scene until it passes the audit.

\medskip
\noindent\textbf{Scene Perception.}
This stage turns the inputs into the initial scene description, \ie the object specs $s_i^{(0)}$ (\cref{sec:method:repr}), through two consecutive agent steps. First, \texttt{list\_objects} inspects all frames of the input video and lists every observed object in $O$. Then, \texttt{create\_objects} launches three sub-agents in parallel, one per object category: buildings, vehicles, and street (sidewalks, poles, signs, vegetation, etc.) and road. Each sub-agent uses the \textit{specialized perception} tools (\cref{sec:method:toolkit}) to measure the position, size, shape, style, and color of its objects, and writes them into their initial \specs. 
To keep its context focused, each sub-agent receives only a short core guide with the rules shared by all stages, plus specific instructions for its own category. These \specs are then corrected as needed in the build--audit--fix loop.

\medskip
\noindent\textbf{Build--Audit--Fix Loop.}
The loop is meant to ensure physical validity and metric accuracy (height), while promoting alignment with image evidence.  
Each iteration $k$ of the loop builds a scene version $S^{(k)}$ from the current specs $s_i^{(k)}$ and recipe $R^{(k)}$, audits it, and fixes the flagged errors, until the audit passes and the previews match the input frames. First, the \texttt{build} step first validates that the specs are well-formed, then expands the recipe into a fixed, ordered list of Blender modules, each reading its attached specs to generate shapes from parameters, load precomputed meshes, or apply texture tiles. The result is saved as a \texttt{.blend} file.

Then, the \texttt{audit} step runs a set of automatic checks on $S^{(k)}$. Some are hard pass/fail tests that perform \textit{physical checks} and gate delivery (\eg vehicles resting on the road, no intersecting objects), while others are informative and provide \textit{alignment feedback} to the agent to improve the reconstruction alignment with input frames (\eg report IoU \wrt estimated segmentation masks). Flagged issues are compiled into a structured report (\texttt{problems.md}) that lists the failing checks per object, worst first, together with each error's typical cause and usual fix. Since some errors cannot be measured automatically, such as building appearance, materials, or missing and misclassified objects, the audit also renders low-resolution previews (\texttt{previews.jpg}) of keyframes from each camera beside the corresponding input frames (see \cref{fig:overview}(b) and Supp.~\cref{supp:method:harness}).

Finally, in the \texttt{fix} step, the agent works through \texttt{problems.md} and \texttt{previews.jpg}, traces each problem back to the spec values that caused it, and corrects them, either with a toolkit tool (\eg the refinement tools in \cref{sec:method:toolkit}) or from its own judgment. Each correction is written as a new spec version (\cref{sec:method:repr}), and the agent updates the recipe to $R^{(k+1)}$ for the next build until all checks are successfully passed or an iteration budget has been reached.

\medskip
\noindent\textbf{Delivery.}
Finally, \texttt{render} renders $S^{(K)}$ from the input cameras, and \texttt{finalize} packages the scene and video.

\section{Experimental results}
\label{sec:experiments}

\begin{table*}[t]
\centering
\small
\caption{\textbf{Comparison with SOTA methods} on nuScenes, SS3DM, and KITTI. We report layout accuracy, physical metrics and pixel alignment against baselines. “--” denotes not applicable due to the method not producing fully decomposable geometry.}
\vspace{-2mm}
\label{tab:main}
\setlength{\tabcolsep}{3pt}
\begin{tabular}{@{}ll ccccc ccc ccc@{}}
\toprule
\multicolumn{2}{l}{\multirow{2}{*}{Method}} & \multicolumn{5}{c}{Layout} & \multicolumn{3}{c}{Physical Metrics (\%)} & \multicolumn{3}{c}{Pixel Alignment (\%)} \\
\cmidrule(lr){3-7} \cmidrule(l){8-10} \cmidrule(l){11-13}
 & & Height$\downarrow$ & CD$\downarrow$ & F-Score$\uparrow$ & Recall$\uparrow$ & Prec.$\uparrow$ & Veh.$\downarrow$ & Object$\downarrow$ & Gnd pen.$\downarrow$ & Veh.$\uparrow$ & All obj.$\uparrow$ & Backgr.$\uparrow$ \\
\midrule
\multirow{6}{*}{\rotatebox{90}{nuScenes}} & StreetSurf~\cite{guo2023streetsurf} & 7.49 & 6.51 & 44.2 & 32.9 & \underline{67.2} & -- & -- & -- & -- & -- & 89.7 \\
 & OmniRe~\cite{chen2025omnire} & 9.78 & 7.71 & 37.2 & 27.2 & 59.3 & -- & -- & -- & -- & -- & \textbf{95.9} \\
 & GS-SDF \cite{liu2025gssdf} & 12.10 & 5.96 & \underline{47.3} & 35.0 & \textbf{73.5} & -- & -- & -- & -- & -- & 83.2 \\
 & GVKF~\cite{song2024gvkf} & 8.95 & 6.67 & 39.5 & 34.7 & 45.9 & -- & -- & -- & -- & -- & 83.7 \\
 & Codex (GPT-6 Astra) & \textbf{5.25} & \underline{5.57} & 41.1 & \underline{41.2} & 41.6 & 54.1 & 50.2 & 37.3 & \underline{53.3} & 73.0 & 89.5 \\
 & \textbf{Ours} & \underline{5.60} & \textbf{3.79} & \textbf{48.0} & \textbf{49.7} & 47.2 & \textbf{0.0} & \textbf{1.0} & \textbf{0.3} & \textbf{70.1} & \textbf{78.6} & \underline{94.3} \\
\midrule
\multirow{6}{*}{\rotatebox{90}{SS3DM}} & StreetSurf~\cite{guo2023streetsurf} & 13.60 & \underline{4.98} & 46.5 & 34.9 & 71.6 & -- & -- & -- & -- & -- & \underline{96.5} \\
 & OmniRe~\cite{chen2025omnire} & \underline{11.82} & 5.71 & 43.0 & 30.8 & \textbf{74.0} & -- & -- & -- & -- & -- & \textbf{99.3} \\
 & GS-SDF \cite{liu2025gssdf} & 16.25 & 5.09 & 46.7 & 34.3 & \underline{73.7} & -- & -- & -- & -- & -- & 87.5 \\
 & GVKF~\cite{song2024gvkf} & 12.20 & 5.10 & \underline{47.9} & \underline{37.9} & 66.3 & -- & -- & -- & -- & -- & 83.7 \\
 & Codex (GPT-6 Astra) & 15.04 & 5.14 & 42.2 & 35.1 & 55.1 & 66.7 & 70.7 & 14.9 & 49.0 & 54.5 & 93.8 \\
 & \textbf{Ours} & \textbf{7.58} & \textbf{4.82} & \textbf{52.4} & \textbf{44.8} & 67.7 & \textbf{0.0} & \textbf{1.0} & \textbf{0.9} & \textbf{58.5} & \textbf{54.9} & 94.2 \\
\midrule
\multirow{6}{*}{\rotatebox{90}{KITTI}} & StreetSurf~\cite{guo2023streetsurf} & \textbf{4.43} & 10.03 & 33.3 & 20.6 & \underline{91.6} & -- & -- & -- & -- & -- & \underline{99.1} \\
 & OmniRe~\cite{chen2025omnire} & 5.70 & 10.47 & 31.0 & 19.6 & 82.3 & -- & -- & -- & -- & -- & \textbf{99.7} \\
 & GS-SDF \cite{liu2025gssdf} & 8.48 & 10.71 & 27.5 & 16.5 & \textbf{96.0} & -- & -- & -- & -- & -- & 78.8 \\
 & GVKF~\cite{song2024gvkf} & 6.25 & 12.86 & 26.9 & 18.6 & 69.7 & -- & -- & -- & -- & -- & 94.6 \\
 & Codex (GPT-6 Astra) & 7.57 & \underline{8.39} & \underline{38.0} & \underline{31.2} & 62.8 & 58.4 & 33.3 & 28.2 & 50.6 & 58.4 & 97.0 \\
 & \textbf{Ours} & \underline{5.31} & \textbf{7.11} & \textbf{54.2} & \textbf{44.9} & 70.3 & \textbf{0.0} & \textbf{0.0} & \textbf{0.0} & \textbf{78.2} & \textbf{69.7} & 96.4 \\
\bottomrule
\end{tabular}
\end{table*}
\begin{figure*}[t]
\centering
\includegraphics[width=0.98\textwidth]{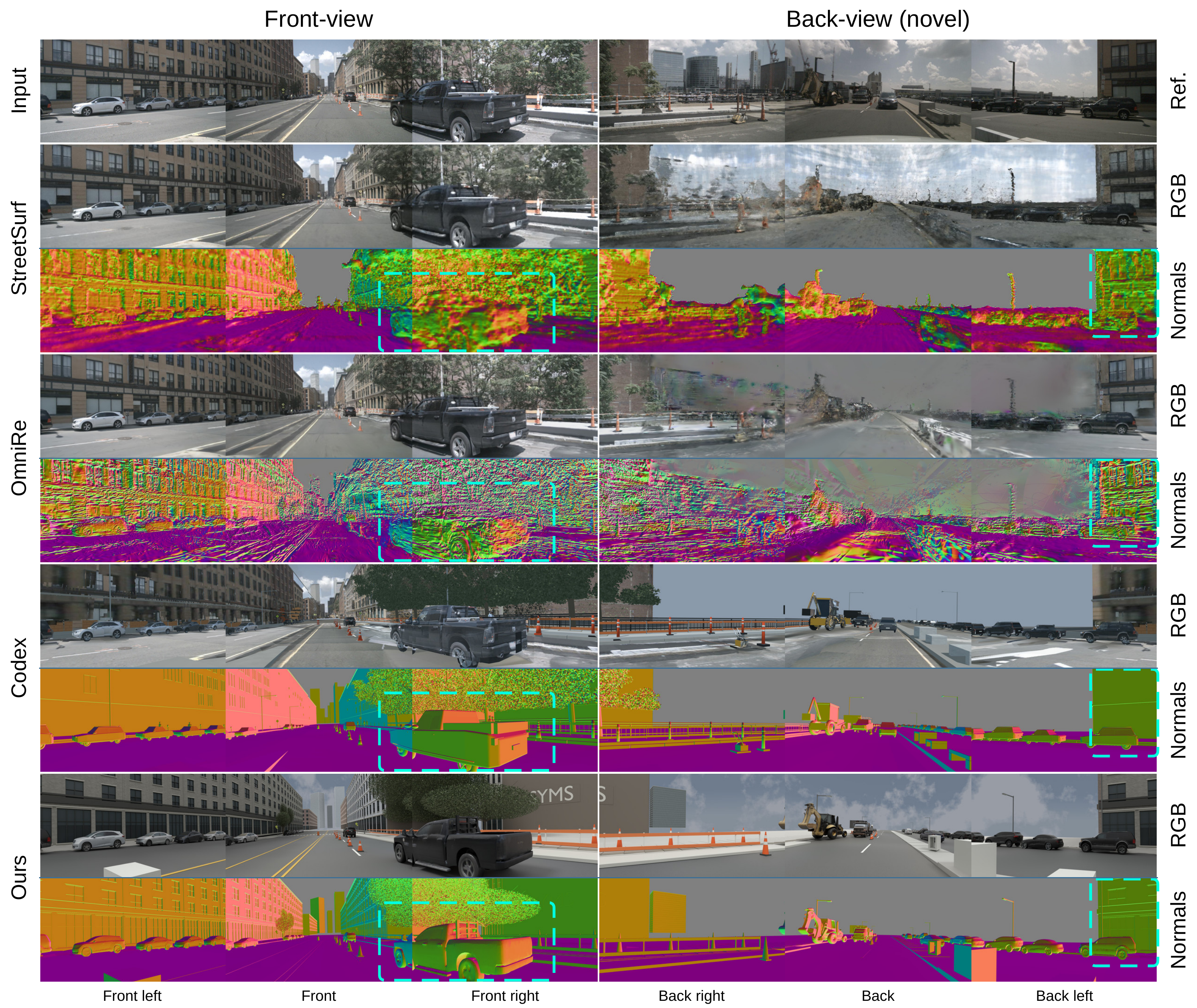}
\vspace{-3mm}
\caption{\textbf{Comparison of reconstructions.} We visualize the reconstructed geometry by different methods, showing both RGB renders and the normals for the input view 3 frontal cameras (front-view) and a extreme novel view held out back cameras (back-view). StreetSurf and OmniRe produce noisy geometry while Codex produces clean but coarse reconstruction that lacks details.
Seq: scene-0230 nuScenes~\cite{caesar2020nuscenes}.}
\label{fig:qualitative}
\end{figure*}
\begin{figure}[t]
\centering
\includegraphics[width=0.95\columnwidth]{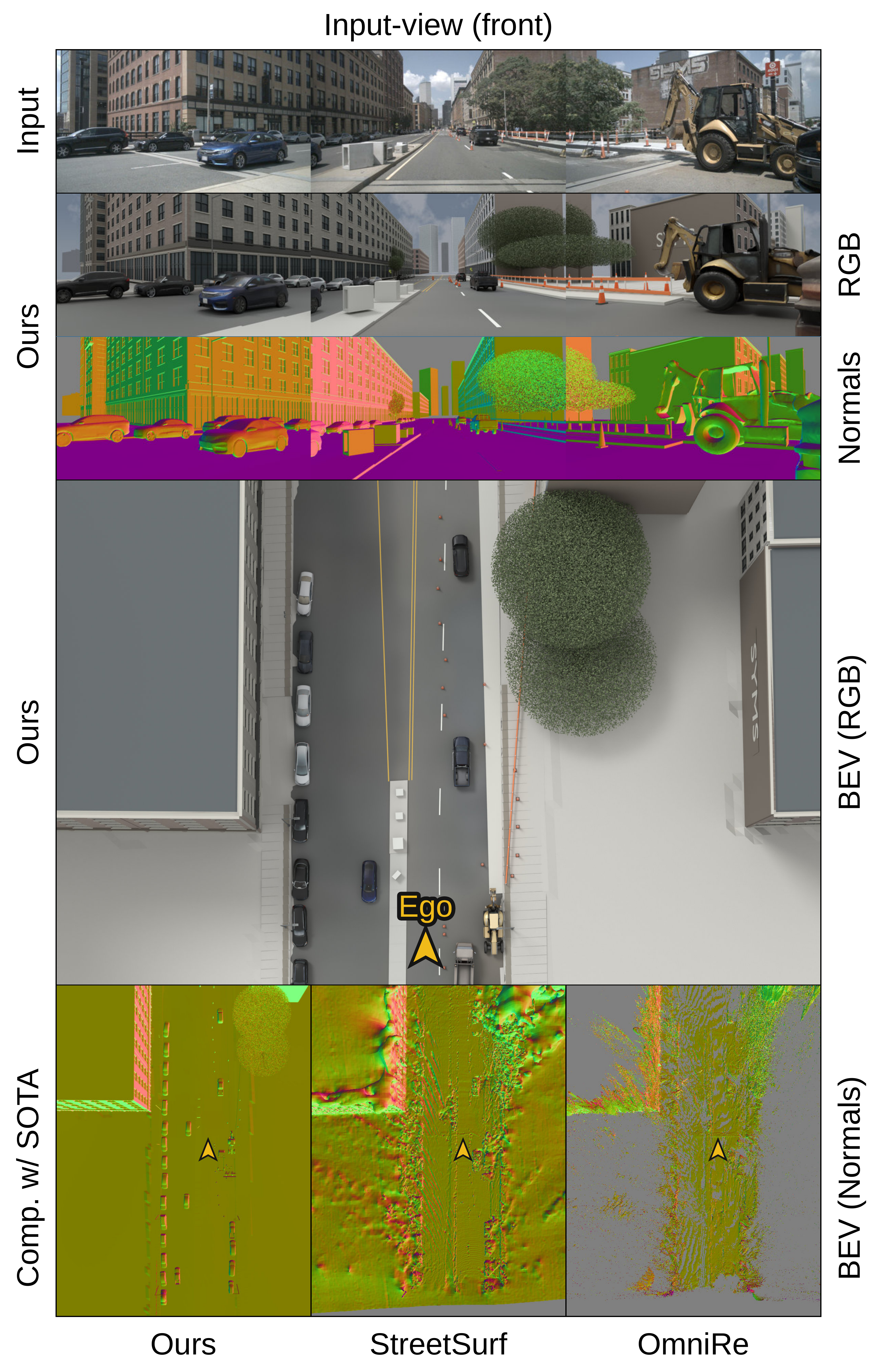}
\vspace{-3mm}
\caption{\textbf{Comparison of complete geometry.} Our method reconstruct complete objects which can be seen from BEV while SOTA methods only reconstruct visible parts and partial geometry.}
\label{fig:qualitative_bev}
\end{figure}
\begin{figure}[t]
\centering
\includegraphics[width=0.99\columnwidth]{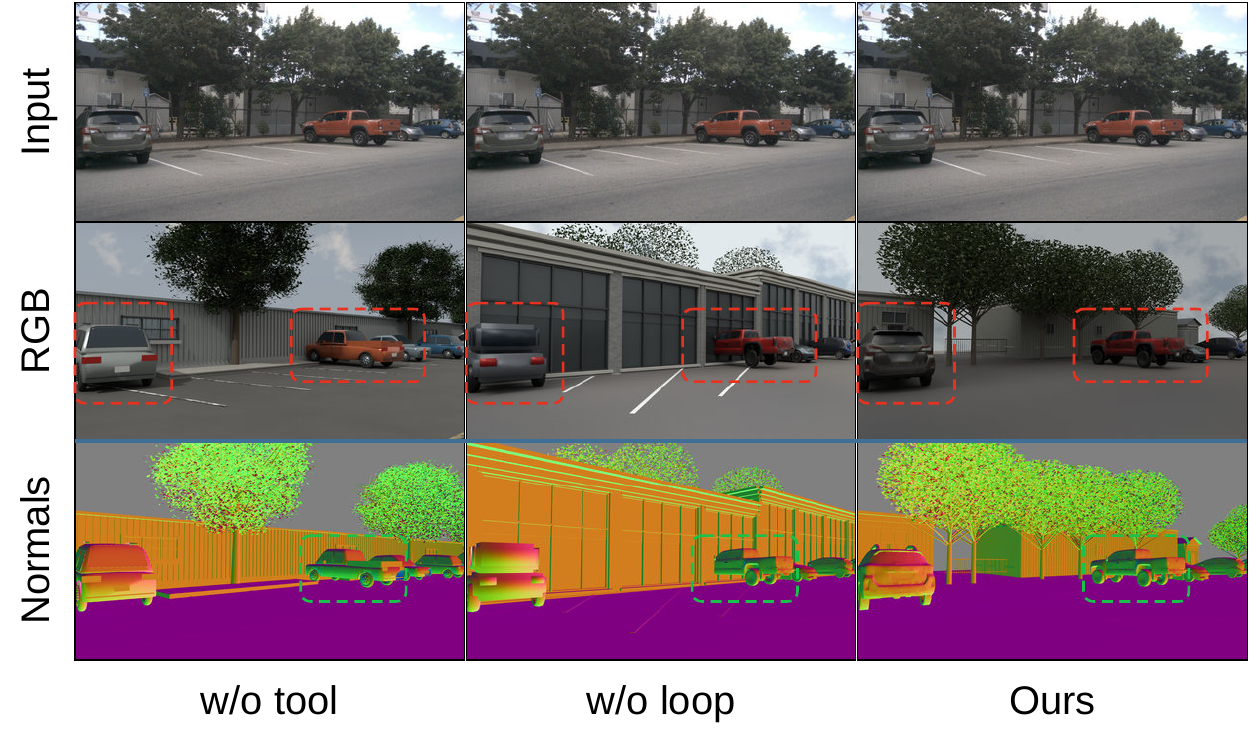}
\vspace{-3mm}
\caption{\textbf{Qualitative ablation.} Red boxes highlight difference in reconstruction details; green box, difference in collisions.}
\label{fig:visual_ablation}
\end{figure}
\begin{table*}[t]
\centering
\small
\caption{\textbf{Ablation across main components} on nuScenes dataset.
Best results are in \textbf{bold}, second best are \underline{underlined}.}
\vspace{-2mm}
\label{tab:ablation_components}
\setlength{\tabcolsep}{3pt}
\begin{tabular}{@{}l ccccc ccc ccc@{}}
\toprule
\multirow{2}{*}{Method} & \multicolumn{5}{c}{Layout} & \multicolumn{3}{c}{Physical Metrics (\%)} & \multicolumn{3}{c}{Pixel Alignment (\%)} \\
\cmidrule(lr){2-6} \cmidrule(lr){7-9} \cmidrule(l){10-12}
 & Height$\downarrow$ & CD$\downarrow$ & F-Score$\uparrow$ & Recall$\uparrow$ & Prec.$\uparrow$
 & Veh.$\downarrow$ & Object$\downarrow$ & Gnd. pen.$\downarrow$
 & Veh$\uparrow$ & All obj.$\uparrow$ & Backgr.$\uparrow$ \\
\midrule
w/o toolkit                  & 8.32             & 5.08             & 40.8             & 40.5             & 42.2             & \textbf{0.0}     & 4.5              & 2.9              & 66.0             & 73.5             & 92.0             \\
w/o loop                     & 8.05             & 4.12             & \textbf{48.5}    & \underline{48.8} & \textbf{48.4}    & 11.2             & 11.3             & 7.7              & \textbf{70.6}    & 75.2             & 92.0             \\
w/o phys. checks              & \underline{6.12} & \underline{3.98} & 43.9             & 43.1             & 44.9             & 29.2             & 15.6             & 26.1             & 69.2             & \underline{77.6} & \underline{93.1} \\
w/o align. feedback        & 6.48             & 4.38             & 46.9             & 46.4             & \underline{47.7} & \textbf{0.0}     & \underline{1.1}  & \underline{0.3}  & 68.3             & 76.6             & 93.0             \\
\midrule
\textbf{Ours}     & \textbf{5.60}    & \textbf{3.79}    & \underline{48.0} & \textbf{49.7}    & 47.2             & \textbf{0.0}     & \textbf{1.0}     & \textbf{0.3}     & \underline{70.1} & \textbf{78.6}    & \textbf{94.3}    \\
\bottomrule
\end{tabular}
\end{table*}

\subsection{Setup}
\label{sec:experiments:setup}
\noindent\textbf{Baselines.}
We compare against SOTA methods \cite{guo2023streetsurf,chen2025omnire,liu2025gssdf,song2024gvkf} for driving scene reconstruction. All methods are evaluated using their publicly available code. Since no prior agentic method addresses outdoor driving scenes, we compare with a general-purpose harness, Codex~\cite{openai2026gpt6astra}. It receives a single fixed prompt (see Supp. \cref{supp:setup:prompts}) and access to Blender through MCP. All baselines are provided the same inputs as our method: video frames at 2Hz for nuScenes and KITTI-360 and 2.5Hz for SS3DM, LiDAR points and on-device logs. Some newer methods are not included as baselines due to a lack of available public code.

\medskip
\noindent\textbf{Datasets.}
We evaluate on three driving datasets: the real-world nuScenes~\cite{caesar2020nuscenes}, KITTI-360~\cite{liao2022kitti360} and SS3DM~\cite{hu2024ss3dm}, which is based on CARLA~\cite{dosovitskiy2017carla}. We use three  scenes for each and only the front cameras in all cases. For the exact scenes and setup used, refer to Supp. \cref{supp:benchmark}. Among these datasets, only SS3DM provides complete ground-truth geometry. Thus, to measure the accuracy of the layout in real-world datasets, we augment nuScenes and KITTI-360 with
external public data~\cite{lgl2025lod2,lgl2022dom1dgm1,boston2026buildings,usgs2021ma3dep} which provide building footprints and heights (Supp \cref{supp:benchmark}). 

\medskip
\noindent\textbf{Metrics.}
We evaluate \textit{layout}, \textit{physical plausibility}, and \textit{pixel alignment}.
\textit{Layout}: after aligning the reference layout to the sequence's LiDAR points with ICP~\cite{besl1992icp}, we measure building placement and coverage via height absolute error, Chamfer distance (CD, in meters), precision (Rec$\rightarrow$GT), recall (GT$\rightarrow$Rec), and F-Score.
\textit{Physical plausibility} metrics: we measure the percentage of \emph{invalid} contacts of vehicles (Veh.) and other objects (Object) with the reconstructed ground, \ie within 0.1\,m above or below it, and ground penetration (Gnd pen.), \ie objects sunk deeper than 0.1\,m.
\textit{Pixel alignment}: we compute the IoU between reference masks and masks obtained by reprojecting the reconstructed 3D points of each class: vehicles (Veh.), all other objects (All obj.), and background (Backgr.).
For methods without instances, we report background IoU only; for nuScenes, which lacks GT masks, we use estimated reference masks. Please refer to Supp.~\cref{supp:setup:eval} for detailed definitions

\subsection{Implementation details.}
All agents run in the Codex CLI with GPT-6-Astra 
including the Codex baseline.
Each run executes inside a sandbox that exposes only the scene's data, the toolkit and the run's own folder, so an agent can neither reuse earlier reconstructions nor modify the input data. The toolkit builds, audits and renders every scene in headless Blender~5.2, uses SAM3~\cite{carion2026sam3} for segmentation and SAM3D~\cite{chen2026sam3d} for vehicle meshes. See Supp.~\cref{supp:setup:implementation} for more implementation details.

\subsection{Comparison with SOTA}

\noindent\textbf{Quantitative Results.}
\cref{tab:main} compares our method with the baselines. Our method achieves the best overall layout estimation (F-Score), physical plausibility, and object alignment. 
While StreetSurf, OmniRe, and GS-SDF, attain higher precision and background IoU, they fit only the observed surfaces of each scene, which yields precise but incomplete geometry, as reflected in their low recall. In contrast, both Codex and our method successfully reconstruct complete geometry, including unobserved regions, by leveraging the agent's reasoning capabilities. Precision favors conservative, partial reconstructions and does not capture object completeness. We provide a detailed qualitative analysis in Supp. \cref{supp:experiments}.

The baselines~\cite{guo2023streetsurf,chen2025omnire,liu2025gssdf,song2024gvkf}
recover a single scene-level surface rather than decomposable object geometry, so physical metrics cannot be evaluated for them, and only OmniRe models moving vehicles as distinct instances, but treats static ones as background.
Codex produces instance-level objects but exhibits wrong contacts and high ground penetration. In contrast, our method eliminates vehicle collisions on all three datasets, substantially reduces object and ground penetration, and yields better object alignment (see Veh. and All obj. IoU) by benefiting from our harness's build-audit-fix loop and the specific checks in place.

\medskip
\noindent\textbf{Qualitative Results}
\cref{fig:qualitative} compares our method with StreetSurf~\cite{guo2023streetsurf}, OmniRe~\cite{chen2025omnire}, and Codex. For each method, we render RGB images and surface normals from the front cameras (input views) and from the back cameras, which are held out (novel views). From input views, StreetSurf and OmniRe reproduce the input frames closely in RGB, but their normals reveal that geometry is noisy and not clearly distinguishable from the background (see cyan boxes). In the novel views, this also becomes visible in RGB, where both produce blurry renderings that lose the structure of the scene caused by view-dependency nature of these reconstruction methods. 
Codex, in contrast, produces complete geometry, but without dedicated tools and audit checks, it approximates objects with coarse primitives \eg the pickup truck and buildings. Moreover, it directly pastes pixels on top of the geometry without producing real texture or details. 
Our method, with a toolkit that grounds object measurements in LiDAR and images and a build--audit--fix loop that corrects placement errors, reconstructs planar building facades, and detailed vehicle meshes, which remain consistent in the novel views. Although our renderings are less photorealistic than those of optimization-based methods, our geometry is complete and decomposable into instances. Codex results can also look more photorealistic; however, this results from producing coarse geometry and directly projecting input pixels onto it.  
\cref{fig:qualitative_bev} shows a reconstruction from the input and BEV views showcasing the resulting complete geometry: building roofs, vehicles, trees, and road markings are reconstructed even though the cameras never observe them from above. Please refer to Supp.~\cref{supp:qualitative} and the videos for additional qualitative results and comparison with other baseline models.

\subsection{Ablation Study}
We ablate the two main components of our method, the \textit{toolkit} and the \textit{build--audit--fix loop} as well as the main audit tools, \textit{physical checks} and \textit{alignment feedback}. All ablations are run once on each of the three nuScenes scenes with the same LLM agent and prompt (see Supp. \cref{supp:setup:prompts}). \cref{tab:ablation_components} reports their means.

\noindent\textbf{Toolkit.}
To ablate the toolkit, we disable the agent's access to it, while keeping the build--audit--fix loop and the audit's geometric checks and outputs. The agent must therefore perceive and model every object with its own scripts. Without the toolkit, performance on all metrics drop. While physical metrics drop, it is not substantial as the \emph{audit} step still forces the agent to pass the \emph{physical checks} before delivering the result. 
This shows that the toolkit mainly contributes to produce more accurate layout geometry: without its tools, the agent cannot reliably recover building extents and heights from raw LiDAR and images alone. Furthermore, as \cref{fig:visual_ablation} shows that the lack of access to SAM3D for generating vehicles leads to a less realistic reconstruction.

\medskip
\noindent\textbf{Build--Audit--Fix Loop.}
To ablate the \emph{loop}, the agent builds and audits the scene only once and then delivers it regardless of the audit's verdict, without previews or fix rounds. A single pass already achieves a layout recall and Chamfer distance comparable to the full method, since most of the layout is determined when the specs are written. However, without the \emph{loop} height error, precision, physical plausibility, and all objects (All obj.) IoU all degrade. The \emph{loop} thus mainly corrects the physical and geometric errors that the audit detects, such as vehicle contact and building heights.
\cref{fig:visual_ablation} shows that without the loop, objects are not correctly placed, \eg, vehicles tend to collide with other objects or float in the air, details or objects are missing or not well aligned \wrt input video.

\medskip
\noindent\textbf{Audit Tools.}
To ablate the audit tools, we disable the agent's access to each group of tools meant for \textit{physical checks} and \textit{alignment feedback}. The ablation shows that tools that perform physical checks substantially help to improve correct vehicle and object contacts and reduce ground penetration, while alignment feedback fosters better alignment with the input video frames.

\section{Conclusion}
\label{sec:conclusion}
We presented \ourmethod, an agentic harness that reconstructs \emph{complete} and \emph{decomposable} driving scenes from multi-view video and LiDAR. An LLM agent measures each object with predefined tools and writes its specification, which a builder converts into a separate mesh, while a build--audit--fix loop corrects physical errors and improves alignment with the input frames. Experiments on three driving datasets show that \ourmethod recovers more complete geometry than methods that fit the observations and places objects more plausibly than a general-purpose coding agent. We see this as a step towards obtaining instance-level digital twins of driving scenes.
\vspace{-4mm}
\paragraph{Limitations}
Our method relies on a frontier LLM we do not control, so reconstructions may vary across runs, although every accepted scene passes the same audit checks. Since most objects are generated procedurally from parameters, the assets are complete and detailed but simplified, and their fine geometry and appearance may deviate from the real scene. Finally, we focus on static structures and tracked vehicles, leaving other dynamic actors, such as pedestrians, for future work.

\section{Acknowledgment}
The authors would like to thank
Yuan Li, Bardienus Duisterhof, Hanz Cuevas Velasquez, and Yehonathan Litman
for their insightful discussions.

{
    \small
    \bibliographystyle{ieeenat_fullname}
    \bibliography{main}
}

\clearpage
\maketitlesupplementary
\appendix

This supplementary material provides additional details on the method (\cref{supp:method}) and experimental setup (\cref{supp:setup}), along with further experimental results (\cref{supp:experiments}) and extended visualizations (\cref{supp:qualitative}). Finally, we detail how we obtain the benchmark that complements nuScenes~\cite{caesar2020nuscenes} and KITTI-360~\cite{liao2022kitti360} datasets (\cref{supp:benchmark}).

\section{Method Details}
\label{supp:method}

\subsection{List of Tools in the Toolkit}
\label{supp:method:tools}

We group the tools in our toolkit by the three stages in our harness: Scene Perception, Build-Audit-Fix Loop, and Delivery. The tools are for perception, asset creation, and refinement. The tools under \cref{tab:supp:tools-loop} contain the \emph{Builder} (\ie, \texttt{build} tool plus \texttt{blender}). 


\begin{table}[t]
\centering
\small
\caption{Scene Perception tools.}
\label{tab:supp:tools-perception}
\begin{tabularx}{\linewidth}{@{}lY@{}}
\toprule
Tool & Description \\
\midrule
\multicolumn{2}{@{}l}{\textbf{Perception -- General}} \\
\texttt{look} & Creates image sheets for the agent to look at \\
\texttt{lidar} & LiDAR measurements (\eg, profiles, ground planes, radii of round objects) \\
\texttt{triangulate} & Unproject pixels to 3D points \\
\texttt{segment} & Generate SAM3 masks \\
\midrule
\multicolumn{2}{@{}l}{\textbf{Perception -- Specialized}} \\
\addlinespace[0.8em]
\multicolumn{2}{@{}l}{\emph{\textbf{Buildings}}} \\
\texttt{facade-planes} & Finds the building fronts along the street as vertical planes in the LiDAR points\\
\texttt{footprint} & Footprint polygons where a wall clearly isn't square \\
\texttt{skyline} & Estimate the skyline \\
\texttt{colors} & Facade colours, measured in the images \\
\addlinespace[0.8em]
\multicolumn{2}{@{}l}{\emph{\textbf{Street and Road}}} \\
\texttt{ground} & The ground's height at any point \\
\texttt{street-candidates} & Finds poles, posts and trunks in the LiDAR \\
\texttt{sidewalks} & Raised ground from the images, edges at the LiDAR curbs \\
\texttt{bridge} & Bridge railings and barriers \\
\addlinespace[0.8em]
\multicolumn{2}{@{}l}{\emph{\textbf{Vehicles}}} \\
\texttt{sam3d-frames} & Matched SAM3D assets and best views \\
\texttt{sam3d-generate} & Generates SAM3D meshes \\
\texttt{vehicle-mesh} & Decimates, bakes the texture and scales to real size \\
\texttt{vehicle-fit} & Measures mesh height from the images \\
\texttt{align} & Position, heading and scale from the images \\
\texttt{alignment} & Each vehicle against its masks \\
\midrule
\multicolumn{2}{@{}l}{\textbf{World}} \\
\texttt{ingest} & Turns the dataset scene into one metric world (fused LiDAR, cameras, render schedule) \\
\texttt{sun} & The sun's direction and strength, from the images' shadows \\
\texttt{sky} & Sky colour and clouds, measured from the images \\
\texttt{camera-gains} & Each image's exposure and white balance \\
\bottomrule
\end{tabularx}
\end{table}

\begin{table}[t]
\centering
\small
\caption{Build-Audit-Fix Loop tools.}
\label{tab:supp:tools-loop}
\begin{tabularx}{\linewidth}{@{}lY@{}}
\toprule
Tool & Description \\
\midrule
\texttt{specs} & Specs check \\
\texttt{ground-mesh} & The ground around the street as a mesh \\
\texttt{textures} & Brick and asphalt tiles \\
\texttt{build} & Recipe to \texttt{.blend} and GLB \\
\texttt{audit} & Checks the built scene \\
\texttt{problems} & The worst-first problem list \\
\texttt{outline-jobs} & The audit's vehicle outline jobs \\
\texttt{occlusion} & Which object hides an outline \\
\texttt{buildings} & Buildings against the photos' masks \\
\texttt{support-fit} & Puts vehicles and street objects onto the built surfaces \\
\texttt{review} & Accepts or corrects far context, the bridge or the sun \\
\texttt{blender} & Runs the agent's Blender scripts headless \\
\bottomrule
\end{tabularx}
\end{table}

\begin{table}[t]
\centering
\small
\caption{Delivery tools.}
\label{tab:supp:tools-delivery}
\begin{tabularx}{\linewidth}{@{}lY@{}}
\toprule
Tool & Description \\
\midrule
\texttt{render} & Renders frames at the source cameras \\
\bottomrule
\end{tabularx}
\end{table}

\subsection{Harness}
\label{supp:method:harness}

\begin{figure}[t]
\centering
\includegraphics[width=0.98\columnwidth]{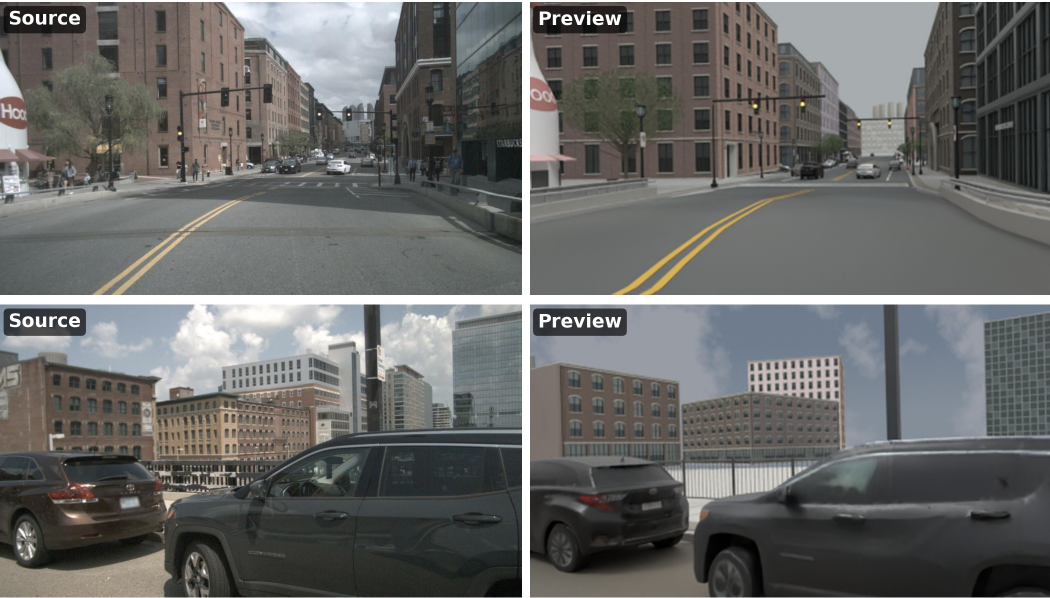}
\vspace{-1mm}
\caption{\textbf{Previews for visual inspection.} Each source photo (left) is shown next to a preview render of the reconstructed scene from the same camera (right). The agent compares these pairs to find and correct details that the numerical checks do not capture.}
\label{fig:supp:preview}
\end{figure}

As we mention in the main text, numerical checks alone cannot capture every aspect of a scene, such as the shape of a building, the color of a vehicle, or a missing street object. For this reason, the harness renders the current scene from the dataset cameras and places each render, which we call a preview, next to the corresponding source photo (Fig.~\ref{fig:supp:preview}). The agent inspects these image pairs and uses them to find and correct details that the metrics do not reveal. In this way, visual inspection complements the quantitative checks and guides the refinement of the scene toward the input images.

\subsection{Prompts}
\label{supp:setup:prompts}
In \cref{lst:our_prompt}, we show the simple prompt we use for both the \emph{general-purpose harness} baselines (\ie, Codex~\cite{openai2026gpt6astra} and Claude Code~\cite{anthropic2025claudecode}) and our method. 
In \cref{lst:detailed_prompt}, we show the detailed prompt we use for ablating the efficiency of our method, see \cref{tab:ablation_efficiency}.

\section{Experimental Setup}
\label{supp:setup}
\subsection{Evaluation Setup}
\label{supp:setup:eval}

\paragraph{Baselines.}
We compare against three types of baselines. The first type is optimization-based reconstruction methods designed for driving scenes: StreetSurf~\cite{guo2023streetsurf} and OmniRe~\cite{chen2025omnire}. They are the strongest methods in this setting with public code; later methods have no code available. The second type is surface-oriented Gaussian splatting methods, GS-SDF~\cite{liu2025gssdf} and GVKF~\cite{song2024gvkf}, which are known to recover more accurate surfaces and therefore are also strong baselines. The third type is general-purpose coding agents, Codex and Claude Code, which build the scene in Blender through the MCP interface and are used without our harness.

\paragraph{Datasets.}
We evaluate on three scenes from each of three datasets. From nuScenes~\cite{caesar2020nuscenes}, we use scene-0076, scene-0103 and scene-0230. From SS3DM~\cite{hu2024ss3dm}, we use Town01\_150, Town05\_150 and Town10\_200. From KITTI-360~\cite{liao2022kitti360}, we use three clips: frames 2890--2996 and frames 980--1092 of sequence 2013\_05\_28\_drive\_0009\_sync, and frames 112--166 of sequence 2013\_05\_28\_drive\_0010\_sync.

\paragraph{Metrics.}

\emph{Layout:}
We measure the city layout as the bird's-eye view ($xy$) outlines (\ie, building's footprint seen from above) of the reconstructed buildings, compared with reference building footprints. We use the Boston city model on nuScenes, the town's building meshes on SS3DM, and the LoD2 footprints on KITTI-360 (refer to \cref{supp:benchmark} for more detail on how we obtain these).
Only reference buildings observed (\ie, touched) by the LiDAR are scored. 
For methods that export separate objects (Ours, Codex, and Claude Code), each building is represented by its footprint outline.
Render-only baselines (StreetSurf, OmniRe, GS-SDF and GVKF) have no building objects, so we back-project their rendered depth at the pixels segmented as building, keep only the surface that several views agree on (in 0.25\,m voxels), and take its vertical wall columns as the outline. Outlines are sampled every 0.25\,m, and the reconstruction side keeps only buildings matched to a reference building. The precision, recall, and F-Score are computed using a 2\,m threshold. 

\emph{Physical metrics:}
These metrics measure whether the scene is physically plausible, and they apply only to methods that produce separate objects. All three use the same ground surface: the road, sidewalk and ground meshes. 

\emph{Pixel alignment:} We check how well each 3D reconstruction lines up with the input images by projecting it into the input video frames using each dataset's provided camera poses. For this, we project the 3D geometry into the images via rasterization, except for OmniRe~\cite{chen2025omnire} for which we use Gaussian splatting. For methods that recover separate objects (\ie, Ours, Codex, Claude Code), we know the semantics of each by design and can compute \emph{Veh.} and \emph{All obj.} metrics. For the rest of the methods, we can only compute \emph{Backgr.} alignment. OmniRe~\cite{chen2025omnire} recovers dynamic actors (\eg, moving vehicles and pedestrians), we exclude those from the \emph{Backgr.} metric.

\subsection{Implementation Details}
\label{supp:setup:implementation}

Our harness runs the Codex command-line agent with the GPT-6 Astra model at its highest reasoning effort. Each scene is reconstructed in a single run with a limit of 5 iterations (build--audit--fix loop) and time limit of at most 200 minutes. The run requires at least one GPU for running local models and rendering the final output video. Every run is isolated in a file-system sandbox (bubblewrap): the agent sees only the input data of its scene, its own project folder and the tools of the harness, while the rest of the file system, including other scenes, earlier runs and evaluation data, is hidden. This prevents the agent from using any information beyond the input we provide. 

\begin{promptlisting*}
\centering
\fbox{\parbox{\dimexpr\linewidth-2\fboxsep-2\fboxrule\relax}{\ttfamily\small
Please reconstruct \textless scene\textgreater{} from the data in \textless path\textgreater.\\[4pt]
Reconstruct the provided real street scene from the synchronized multi-view camera videos/images, LiDAR scans, camera calibration, ego poses, and object annotations. Reconsruct realistic 3D geometry and create complete objects.
}}
\caption{\textbf{Our prompt.} \texttt{\textless scene\textgreater} and \texttt{\textless path\textgreater} are replaced with the scene name and its data folder.}
\label{lst:our_prompt}
\end{promptlisting*}

\begin{promptlisting*}
\centering
\fbox{\parbox{\dimexpr\linewidth-2\fboxsep-2\fboxrule\relax}{\ttfamily\small
Reconstruct \textless scene\textgreater{} from the data in \textless path\textgreater{} in Blender as a complete, metric 3D scene, and refine it to high fidelity in a single run.\\[4pt]
[Goal]\\
-~Use the camera calibration and ego poses to place all observations in one world frame. Use LiDAR as the main constraint for geometry and scale, and the images for boundaries, appearance and details.\\
-~Build roads, sidewalks, buildings and street objects as real 3D geometry, not image planes. Model buildings with procedural generators whose parameters are fitted to LiDAR and multi-view evidence.\\
-~For vehicles and bicycles, run the provided SAM3D tool to generate them, and place each one with correct orientation, location and scale. Do not use other pretrained models.\\
-~Do not reconstruct pedestrians or cyclists.\\
-~Preserve the calibrated cameras and the source timeline so the scene can be replayed from the original viewpoints.\\[4pt]
[Considerations for objects]\\
-~Complex objects should not look naive when built procedurally.\\
-~Double-check for missing or wrongly classified objects.\\
-~For objects and facades with little or no LiDAR, triangulate features across frames and cameras (rooflines, building corners, object bases), and use ground contact, known object sizes and vanishing lines as extra constraints.\\
-~Record the evidence source and confidence of each object (LiDAR / triangulated / ground-contact / assumed).\\
-~Check building heights and positions, and add detail to complex buildings, landmarks and signs.\\
-~Model signage as real geometry or self-generated textures; never bake camera photos onto surfaces.\\
-~For buildings the generator cannot express, extend the generator or compose the building from parts.\\[4pt]
[Checks and deliverables]\\
-~Report building reprojection error, per-object outline IoU, object inventory, ground contact (target: no object more than 0.10 m off the ground) and camera reprojection error. Fix any problem found before finishing.\\
-~Deliver the .blend and .glb files, renders from the original cameras, a side-by-side comparison with the input video.}}
\caption{\textbf{Detailed-prompt baseline prompt.} \texttt{\textless scene\textgreater} and \texttt{\textless path\textgreater} are replaced with the scene name and its data folder.}
\label{lst:detailed_prompt}
\end{promptlisting*}

\section{Additional Experimental Results}
\label{supp:experiments}
We provide more experimental results to complement the main text.
We first provide a comparison with general-purpose harnesses (\cref{supp:experiments:agents}), then provide an experiment that studies the reproducibility of the results (\cref{supp:experiments:reprod}), then show a comparison on the efficiency of our method in terms of token usage and time it takes to compute the results (\cref{supp:experiments:efficiency}). Finally, we present a qualitative study that shows that the precision metric favors conservative, partial reconstructions without capturing object completeness (\cref{supp:experiments:prec}).

\subsection{Comparison with General-Purpose Harnesses}
\label{supp:experiments:agents}

\begin{table*}[t]
\centering
\small
\caption{\textbf{Comparison with general-purpose harnesses.} We compare our method with coding agent baselines (Codex and Claude Code). We report, means over three nuScenes~\cite{caesar2020nuscenes} scenes with the three front cameras. Best results are in \textbf{bold}, second best are \underline{underlined}.}
\label{tab:supp:comp_agents}
\setlength{\tabcolsep}{1pt}
\begin{tabular}{lcccccccccccc}
\toprule
\multirow{2}{*}{Method} & \multicolumn{5}{c}{Layout} & \multicolumn{3}{c}{Physical Metrics (\%)} & \multicolumn{3}{c}{Pixel Alignment (\%)} & Cost \\
\cmidrule(lr){2-6} \cmidrule(lr){7-9} \cmidrule(lr){10-12} \cmidrule(lr){13-13}
 & Height$\downarrow$ & CD$\downarrow$ & F-Score$\uparrow$ & Recall$\uparrow$ & Prec.$\uparrow$
 & Veh$\downarrow$ & Object$\downarrow$ & Gnd pen.$\downarrow$ & Veh.$\uparrow$ & All obj.$\uparrow$ & Backgr.$\uparrow$ & Tokens (M)$\downarrow$ \\
\midrule
Claude Code~\cite{anthropic2025claudecode} & \textbf{4.33} & \underline{4.79} & 37.2 & 36.3 & 38.2 & \underline{5.4} & \underline{43.7} & \underline{15.9} & 20.5 & 69.4 & 87.7 & 118.7 \\
Codex~\cite{openai2026gpt6astra} & \underline{5.25} & 5.57 & \underline{41.1} & \underline{41.2} & \underline{41.6} & 54.1 & 50.2 & 37.3 & \underline{53.3} & \underline{72.3} & \underline{89.5} & \textbf{48.1} \\
Ours & 5.60 & \textbf{3.79} & \textbf{48.0} & \textbf{49.7} & \textbf{47.2} & \textbf{0.0} & \textbf{1.0} & \textbf{0.3} & \textbf{70.1} & \textbf{78.6} & \textbf{94.3} & \underline{48.2} \\
\bottomrule
\end{tabular}
\end{table*}

To complement the main results, in \cref{tab:supp:comp_agents}, we present a comparison of our method to two \emph{general-purpose harnesses}: OpenAI's Codex (GPT6-Astra~\cite{openai2026gpt6astra}), which is included in the main text, and Anthropic's Claude Code (Fable5.2~\cite{anthropic2025claudecode}). To make sure that the runs are reproducible during experimentation and development, we freeze the versions of both harnesses to the following. For Codex we use version Codex 0.164.0-alpha.11.1 and for Claude Code we use Claude Code 2.1.323. Our results use Codex as the agent and use the same version. To make the comparison fair, all methods use the same prompt to start the reconstruction. For details on the prompts refer to \cref{supp:method}.

\cref{tab:supp:comp_agents} shows that our method has the best layout metrics whereas the height is comparable to that for Codex and Claude Code recovers a height closer to the ground truth. 
However, for the rest of the layout metrics, Claude Code presents the lowest score in F-Score (and thus, precision and recall) and worse CD than our method. For physical metrics, Claude Code is better than Codex and our method is the best. For pixel alignment metrics, Codex is better than Claude Code and our method is better than both. Finally, Claude Code is the most costly to run, requiring 118.7M tokens, whereas our method uses almost the same amount of tokens as the Codex baseline and yields better reconstructions, both use less than half tokens than Claude Code. 
For qualitative results, please refer to the supplementary video.

\subsection{Ablation on Reproducibility}
\label{supp:experiments:reprod}

To assess reproducibility, we ran each method five times on each of the three nuScenes scenes with an identical configuration (same input prompt and harness, model, and inputs), so that run-to-run variation stems only from the stochasticity of the agent. Each group of runs covering the three scenes forms one round of runs. For each metric, we first average the three per-scene values within a round, which yields one score per round, comparable to a single entry of our main tables. We then report the mean of the five round scores together with their sample standard deviation (with Bessel’s correction, $n-1$). This standard deviation therefore quantifies how much a reported table entry would vary had the full experiment been repeated, rather than the variation across scenes.

\newcommand{\spread}[1]{{\scriptsize$\pm$#1}}
\begin{table*}[t]
\centering
\small
\caption{\textbf{Study on Reproducibility.} We report results on nuScenes~\cite{caesar2020nuscenes} dataset. Each method is run five times on each scene;
we report the mean $\pm$ standard deviation over the five rounds, a round being the mean over the scenes.
Best results are in \textbf{bold}.}
\vspace{-2mm}
\label{tab:ablation_reproducibility}
\setlength{\tabcolsep}{3pt}
\begin{tabular}{@{}l ccccc ccc ccc@{}}
\toprule
\multirow{2}{*}{Method} & \multicolumn{5}{c}{Layout} & \multicolumn{3}{c}{Physical Metrics (\%)} & \multicolumn{3}{c}{Pixel Alignment (\%)} \\
\cmidrule(lr){2-6} \cmidrule(lr){7-9} \cmidrule(l){10-12}
 & Height$\downarrow$ & CD$\downarrow$ & F-Score$\uparrow$ & Recall$\uparrow$ & Prec.$\uparrow$
 & Veh.$\downarrow$ & Object$\downarrow$ & Gnd. pen.$\downarrow$
 & Veh$\uparrow$ & All obj.$\uparrow$ & Backgr.$\uparrow$ \\
\midrule
Codex~\cite{openai2026gpt6astra}
 & 10.44\spread{7.57} & 5.02\spread{0.52} & 42.6\spread{2.1} & 42.4\spread{2.6} & 44.0\spread{6.2}
 & 54.8\spread{11.6} & 49.2\spread{4.9} & 38.9\spread{14.6}
 & 46.1\spread{10.3} & 71.1\spread{2.4} & 89.4\spread{1.4} \\
\textbf{Ours}
 & \textbf{6.33}\spread{0.97} & \textbf{3.76}\spread{0.24} & \textbf{50.3}\spread{2.2} & \textbf{50.0}\spread{0.8} & \textbf{51.1}\spread{4.1}
 & \textbf{0.0}\spread{0.0} & \textbf{1.2}\spread{0.4} & \textbf{0.5}\spread{0.3}
 & \textbf{69.8}\spread{0.3} & \textbf{78.5}\spread{0.4} & \textbf{94.1}\spread{0.2} \\
\bottomrule
\end{tabular}
\end{table*}

Table~\ref{tab:ablation_reproducibility} reports the mean and standard deviation of each metric over five independent runs on each scene. Our method achieves the best mean score in all metrics. At the same time, its \textbf{spread} across runs is lower than that of the Codex baseline in ten of the eleven metrics, and comparable in F-Score ($\pm$2.2 vs. $\pm$2.1). The difference is most pronounced for the physical and pixel-alignment metrics. For the baseline, the share of vehicles without ground contact varies by $\pm$11.6 points across runs, ground penetration by $\pm$14.6 points, and vehicle IoU by $\pm$10.3 points. For our method, the corresponding values are $\pm$0.0, $\pm$0.3 and $\pm$0.3. A similar trend holds for layout, where the building height error is 6.33$\pm$0.97m for our method and 10.44$\pm$7.57m for the baseline. We attribute the low spread in physical and pixel-alignment metrics to the audit components of our harness, which explicitly check object–ground contact, interpenetration and alignment with the input images before a reconstruction is delivered, so that every run must satisfy the same criteria. These results indicate that our harness yields reproducible reconstructions, whereas the baseline, which relies on the agent alone, varies considerably from run to run and is therefore less reproducible.

\subsection{Ablation on Efficiency}
\label{supp:experiments:efficiency}
\begin{table*}[t]
\centering
\small
\caption{\textbf{Ablation on efficiency.} We report results on nuScenes~\cite{caesar2020nuscenes} scenes with the three front cameras. Codex Simple and our method use a simple prompt (\cref{lst:our_prompt}) and Codex Detailed uses a detailed prompt (\cref{lst:detailed_prompt}).
Best results are in \textbf{bold}, second best are \underline{underlined}.}
\label{tab:ablation_efficiency}
\setlength{\tabcolsep}{1pt}
\begin{tabular}{lccccccccccccc}
\toprule
\multirow{2}{*}{Method} & \multicolumn{5}{c}{Layout} & \multicolumn{3}{c}{Physical Metrics (\%)} & \multicolumn{3}{c}{Pixel Alignment (\%)} & \multicolumn{2}{c}{Cost} \\
\cmidrule(lr){2-6} \cmidrule(lr){7-9} \cmidrule(lr){10-12} \cmidrule(lr){13-14}
 & Height$\downarrow$ & CD$\downarrow$ & F-Score$\uparrow$ & Recall$\uparrow$ & Prec.$\uparrow$
 & Veh$\downarrow$ & Object$\downarrow$ & Gnd pen.$\downarrow$ & Veh.$\uparrow$ & All obj.$\uparrow$ & Backgr.$\uparrow$ & Tokens (M)$\downarrow$ & Time (min)$\downarrow$ \\
\midrule
Codex Simple~\cite{openai2026gpt6astra} & \textbf{5.25} & 5.57 & 41.1 & 41.2 & 41.6 & 54.1 & 50.2 & 37.3 & 53.3 & 72.3 & 89.5 & \textbf{48.1} & \textbf{42.3} \\
Codex Detailed~\cite{openai2026gpt6astra} & 8.30 & \textbf{3.48} & \textbf{55.0} & \textbf{54.6} & \textbf{55.8} & \underline{10.0} & \underline{45.0} & \underline{14.8} & \underline{58.9} & \underline{77.0} & \underline{94.0} & 169.6 & 168.2 \\
Ours & \underline{5.60} & \underline{3.79} & \underline{48.0} & \underline{49.7} & \underline{47.2} & \textbf{0.0} & \textbf{1.0} & \textbf{0.3} & \textbf{70.1} & \textbf{78.6} & \textbf{94.3} & \underline{48.2} & \underline{65.6} \\
\bottomrule
\end{tabular}
\end{table*}

To evaluate efficiency, we compare our method with two baselines that use the same agent (Codex with GPT-6 Astra) on the three nuScenes scenes with the three front cameras. 
All methods reconstruct the scene from the camera images, LiDAR scans, calibration, ego poses and on-device logs. 
The two baselines differ mainly in their prompt. The \emph{Codex Simple} baseline receives a short prompt, see \cref{lst:our_prompt}. In contrast, the \emph{Codex Detailed} baseline receives a prompt that specifies how the reconstruction should be done, see \cref{lst:detailed_prompt}. We report the layout, physical and pixel-alignment metrics, together with their \emph{cost}: the number of tokens consumed by the agent and the wall-clock time of a run, both averaged over the three scenes.

In \cref{tab:ablation_efficiency}, we show that our method is substantially more efficient than prompting Codex with detailed instructions, while producing better reconstructions than either Codex baseline. 
Our method achieves the best physical metrics by a large margin. All vehicles and nearly all static objects are in contact with the ground, and ground penetration is almost eliminated, whereas both baselines leave many objects floating above or sinking into the ground. 
In pixel alignment, our method obtains the highest IoU for vehicles, all objects and background, with the largest gain on vehicles. Among the baselines, the detailed prompt improves all physical and pixel-alignment metrics over the simple prompt, which shows that explicit instructions help the agent but do not close the gap to our harness. 
For layout, our method has a comparable CD with the detailed prompt. While F-Score, recall and precision are behind the detailed prompt, its height error is the largest. 
While the detailed prompt achieves competitive results, it does this at a large token cost (169.6M) and takes much longer to reconstruct the scene (168.2 minutes per scene). In contrast, our token consumption matches that of the simple prompt (48.2M) and our runtime is closer to that of simple prompt's baseline. This efficiency comes from the design of the harness.

\subsection{Analysis on Precision Metric}
\label{supp:experiments:prec}

\begin{figure}[t]
\centering
\includegraphics[width=0.98\columnwidth]{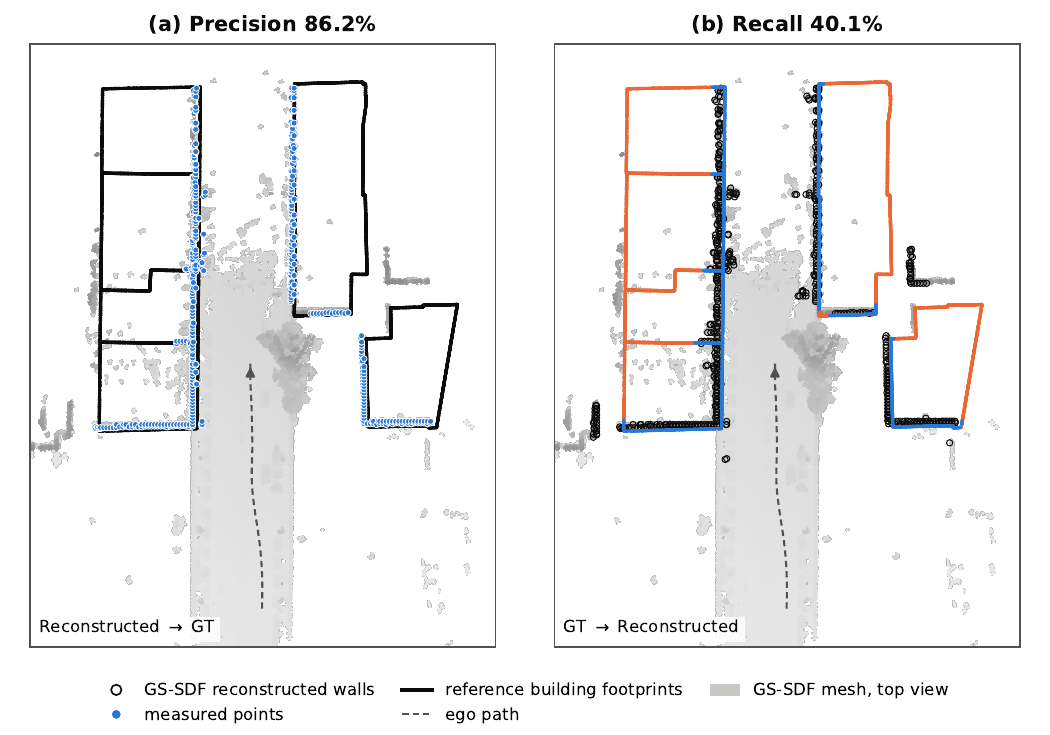}
\vspace{-3mm}
\caption{\textbf{Visualization of precision and recall metrics.} Bird's-eye view of GS-SDF~\cite{liu2025gssdf} on nuScenes~\cite{caesar2020nuscenes} scene-0230. Precision metric favors reconstruction accuracy for visible parts only. Recall instead, penalized reconstructions that are incomplete, (\ie, that extend beyond the visible surfaces).}
\label{fig:supp:precision}
\end{figure}

In \cref{fig:supp:precision}, we show a bird's-eye view of GS-SDF~\cite{liu2025gssdf} on nuScenes scene-0230 (its mesh from above), with the reference building footprints aligned on top. This illustrates that precision favors methods that optimize to recover geometry for the visible surface. In contrast, recall measures how \emph{complete} the reconstruction is and penalizes missing geometry, this results in the optimization-based methods having lower recall than precision. In \cref{fig:supp:precision} we see (a)~Reconstructed$\rightarrow$GT: GS-SDF's reconstructed walls that lie within the threshold of a reference wall (blue); 86.2\% of its walls do. (b)~GT$\rightarrow$Reconstructed: the reference walls that GS-SDF reconstructed within the threshold (blue) and those it missed (orange); only 40.1\% are recovered. The side and back walls, which the cameras and LiDAR along the ego path (dashed) never observe, are missing.

\section{Additional Qualitative Results}
\label{supp:qualitative}
 Here, we show more qualitative result. 
 First, we show the same baselines included in \cref{fig:qualitative} with additional ones that are reported in \cref{tab:main}, namely, GS-SDF~\cite{liu2025gssdf} and GVKF~\cite{song2024gvkf} which use \emph{surface-oriented Gaussians}. We also present qualitative results that show results from a birds-eye view (BEV) to showcase that our method can build scenes with \emph{complete} geometry. 
 Finally, we show additional results for the KITT-360 and the SS3DM results. For more results, please refer to the supplementary videos.

\begin{figure*}[t]
\centering
\includegraphics[width=\textwidth]{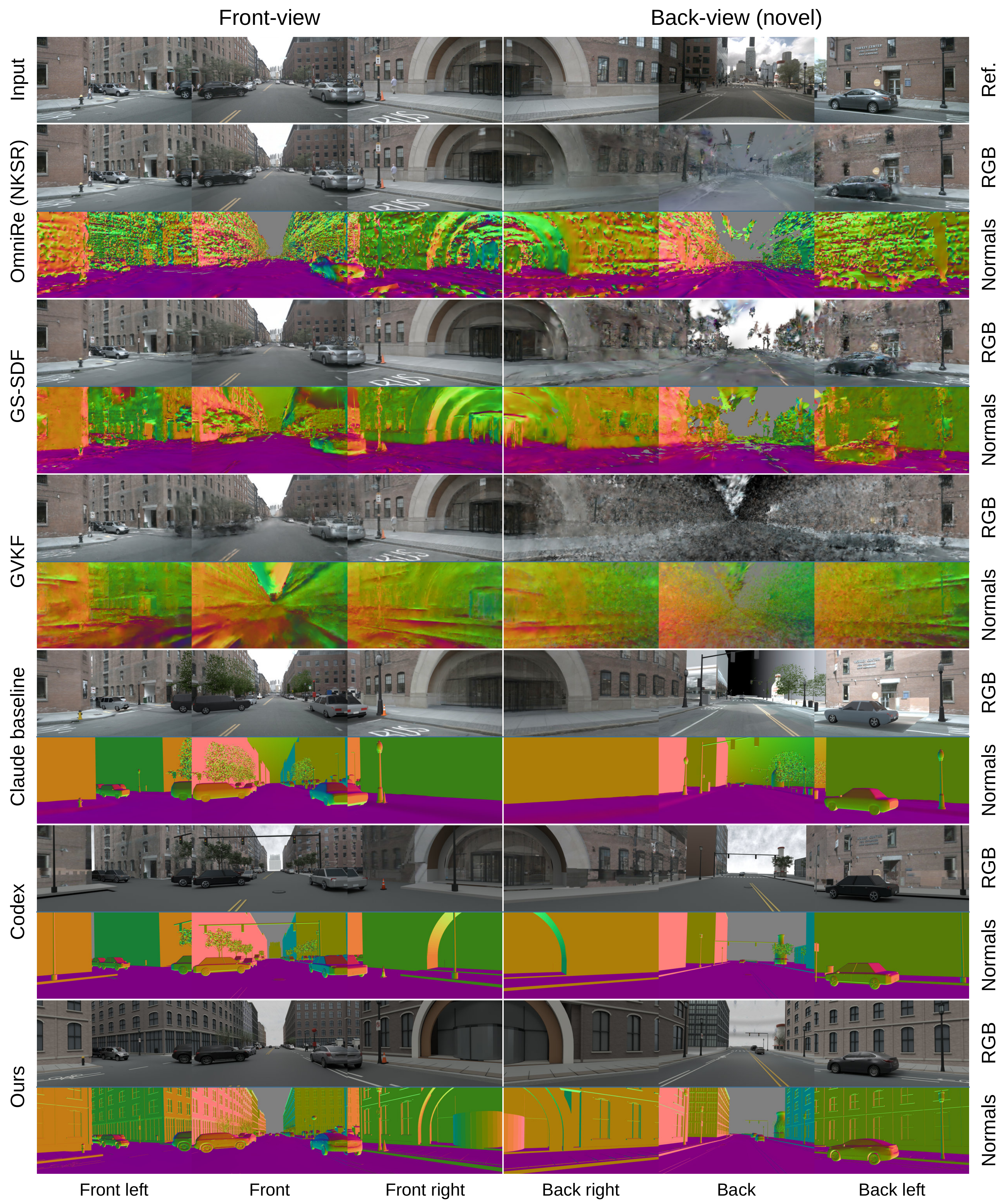}
\vspace{-3mm}
\caption{\textbf{Comparison of reconstructions.} We visualize the reconstructed geometry by different methods, showing both RGB renders and the normals for the input view 3 frontal cameras (front-view) and a extreme novel view held out back cameras (back-view). We show OmniRe's~\cite{chen2025omnire} result that uses NKSR~\cite{huang2023nksr} to produce surface mesh from 3D Gaussians along with surface-oriented Gaussians methods (GS-SDF~\cite{liu2025gssdf} and GVKF~\cite{song2024gvkf}), these produce noisy geometry while Codex and Claude Code produce clean but coarse reconstructions that lack details.
Seq: scene-0103 nuScenes~\cite{caesar2020nuscenes}.}
\label{fig:supp:qual_01}
\end{figure*}

\begin{figure*}[t]
\centering
\includegraphics[width=\textwidth]{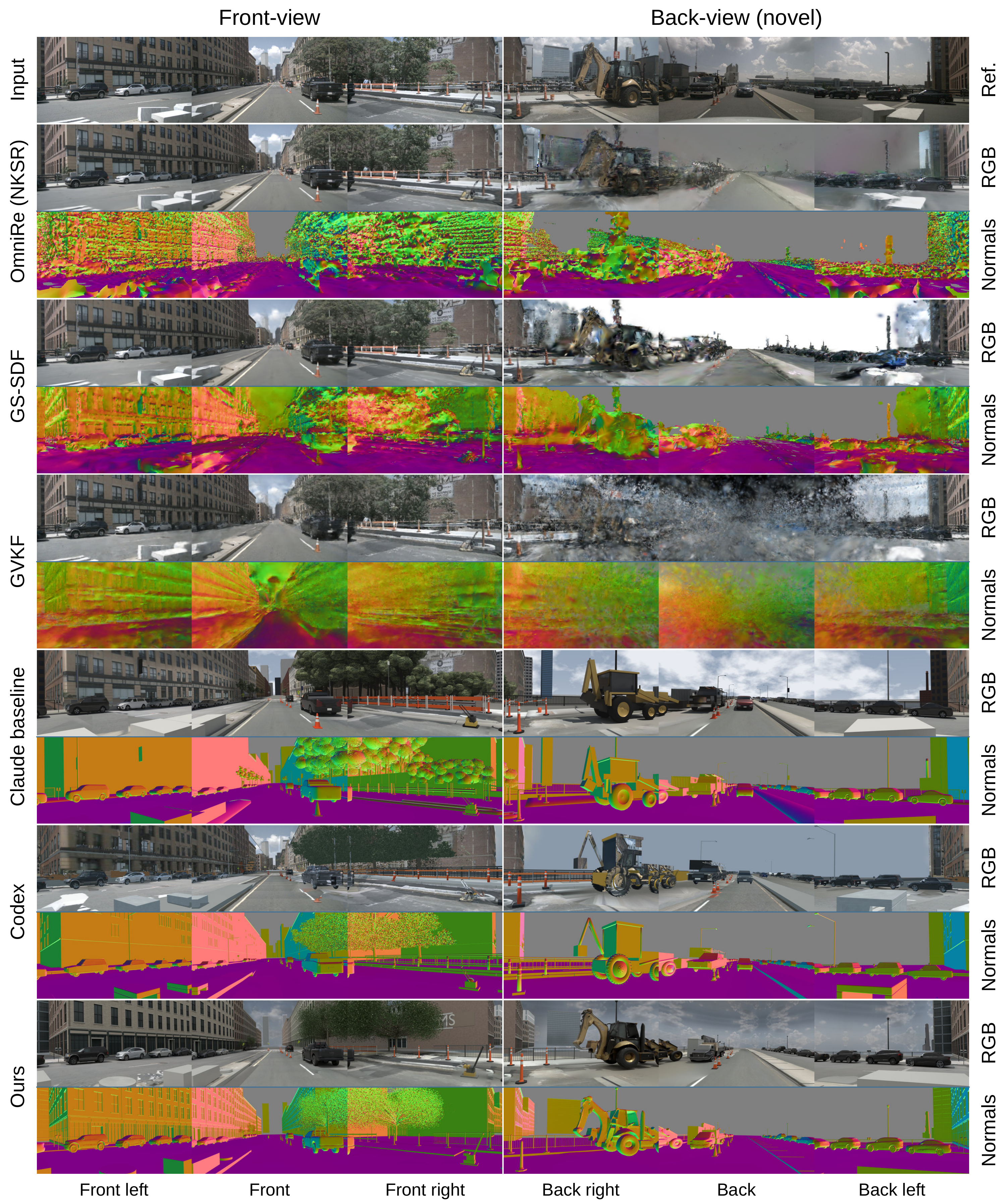}
\vspace{-3mm}
\caption{\textbf{Comparison of reconstructions.} We visualize the reconstructed geometry by different methods, showing both RGB renders and the normals for the input view 3 frontal cameras (front-view) and a extreme novel view held out back cameras (back-view). We show OmniRe's~\cite{chen2025omnire} result that uses NKSR~\cite{huang2023nksr} to produce surface mesh from 3D Gaussians along with surface-oriented Gaussians methods (GS-SDF~\cite{liu2025gssdf} and GVKF~\cite{song2024gvkf}), these produce noisy geometry while Codex and Claude Code produce clean but coarse reconstructions that lack details.
Seq: scene-0230 nuScenes~\cite{caesar2020nuscenes}.}
\label{fig:supp:qual_02}
\end{figure*}

\paragraph{More baselines.}
In \cref{fig:supp:qual_01,fig:supp:qual_02}, we show a comparison of our method with baselines that are known to recover better surfaces: GS-SDF~\cite{liu2025gssdf} and GVKF~\cite{song2024gvkf}. 
For the OmniRe~\cite{chen2025omnire} baseline, we use another variant to obtain a surface mesh from the estimated 3DGS, namely NKSR~\cite{huang2023nksr} from the points of its rendered background depth, as opposed to TSDF~\cite{curless1996volumetric}.
For the results in the main text, OmniRe's surface is obtained by TSDF fusion~\cite{curless1996volumetric} of its rendered background depth (Open3D~\cite{zhou2018open3d}, 0.1\,m voxels), followed by marching cubes~\cite{lorensen1987marching}. In \cref{fig:supp:qual_02}, we show comparison with baselines that use \emph{general-purpose} harnesses to drive LLM agents, \ie, Codex~\cite{openai2026gpt6astra} and Claude Code~\cite{anthropic2025claudecode}.

\begin{figure*}[t]
\centering
\includegraphics[width=0.98\textwidth]{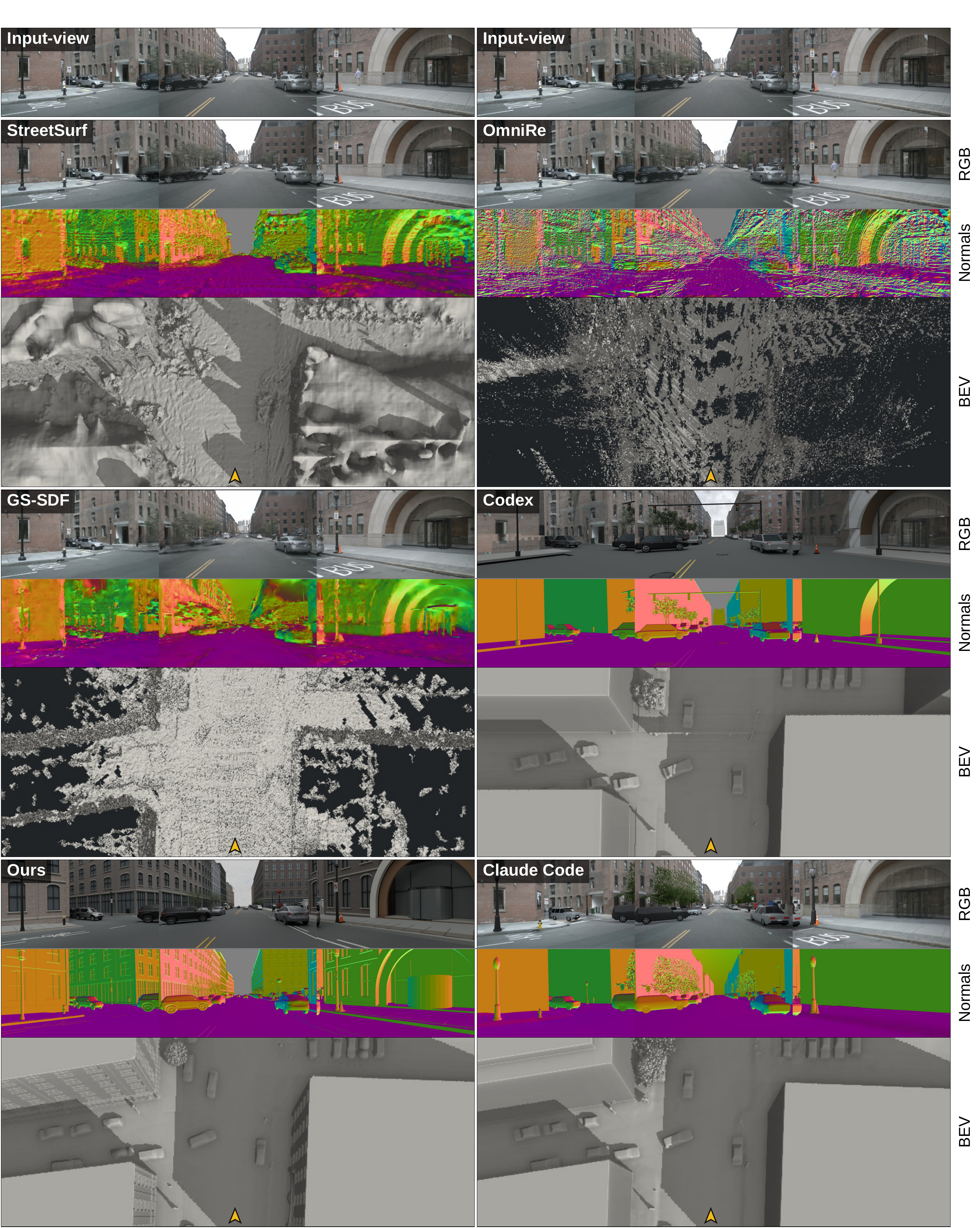}
\vspace{-3mm}
\caption{\textbf{Comparison of complete geometry from BEV.} Our method reconstruct complete objects which can be seen from BEV while optimization-based SoTA methods~\cite{guo2023streetsurf,chen2025omnire,liu2025gssdf} only reconstruct visible parts and partial geometry. Methods based on general-purpose harnesses~\cite{openai2026gpt6astra,anthropic2025claudecode} can recover complete geometry but in most cases it is coarse.Seq: scene-0103 nuScenes~\cite{caesar2020nuscenes}.}
\label{fig:supp:bev}
\end{figure*}

\begin{figure*}[t]
\centering
\includegraphics[width=0.98\textwidth]{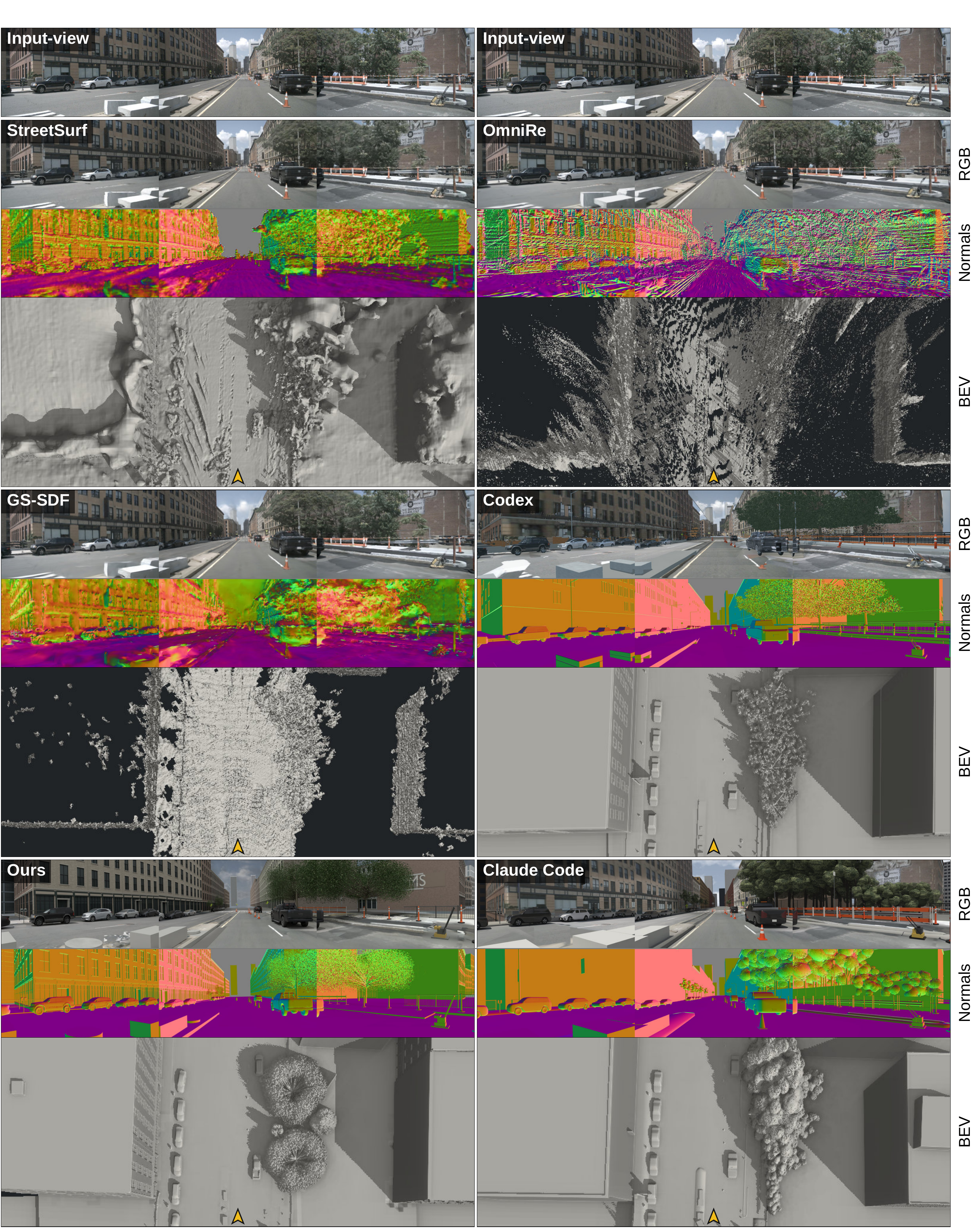}
\vspace{-3mm}
\caption{\textbf{Comparison of complete geometry from BEV.} Our method reconstruct complete objects which can be seen from BEV while optimization-based SoTA methods~\cite{guo2023streetsurf,chen2025omnire,liu2025gssdf} only reconstruct visible parts and partial geometry. Methods based on general-purpose harnesses~\cite{openai2026gpt6astra,anthropic2025claudecode} can recover complete geometry but in most cases it is coarse. Seq: scene-0230 nuScenes~\cite{caesar2020nuscenes}.}
\label{fig:supp:bev02}
\end{figure*}

\paragraph{BEV.}
In \cref{fig:supp:bev,fig:supp:bev02}, we show a comparison of our method with several baselines from the input views as well as the BEV to showcase that our method is capable of reconstructing scenes with complete geometry that extends from those surfaces that are only visible from the input video frames. As shown here, optimization-based baselines struggle to recover complete geometry because the mainly focus on visible surfaces, whereas methods that are based on LLM agents can recover complete geometry. Notably, our method can also recover better geometry details (\eg, buildings, vehicles).

\begin{figure*}[t]
\centering
\includegraphics[width=0.75\textwidth]{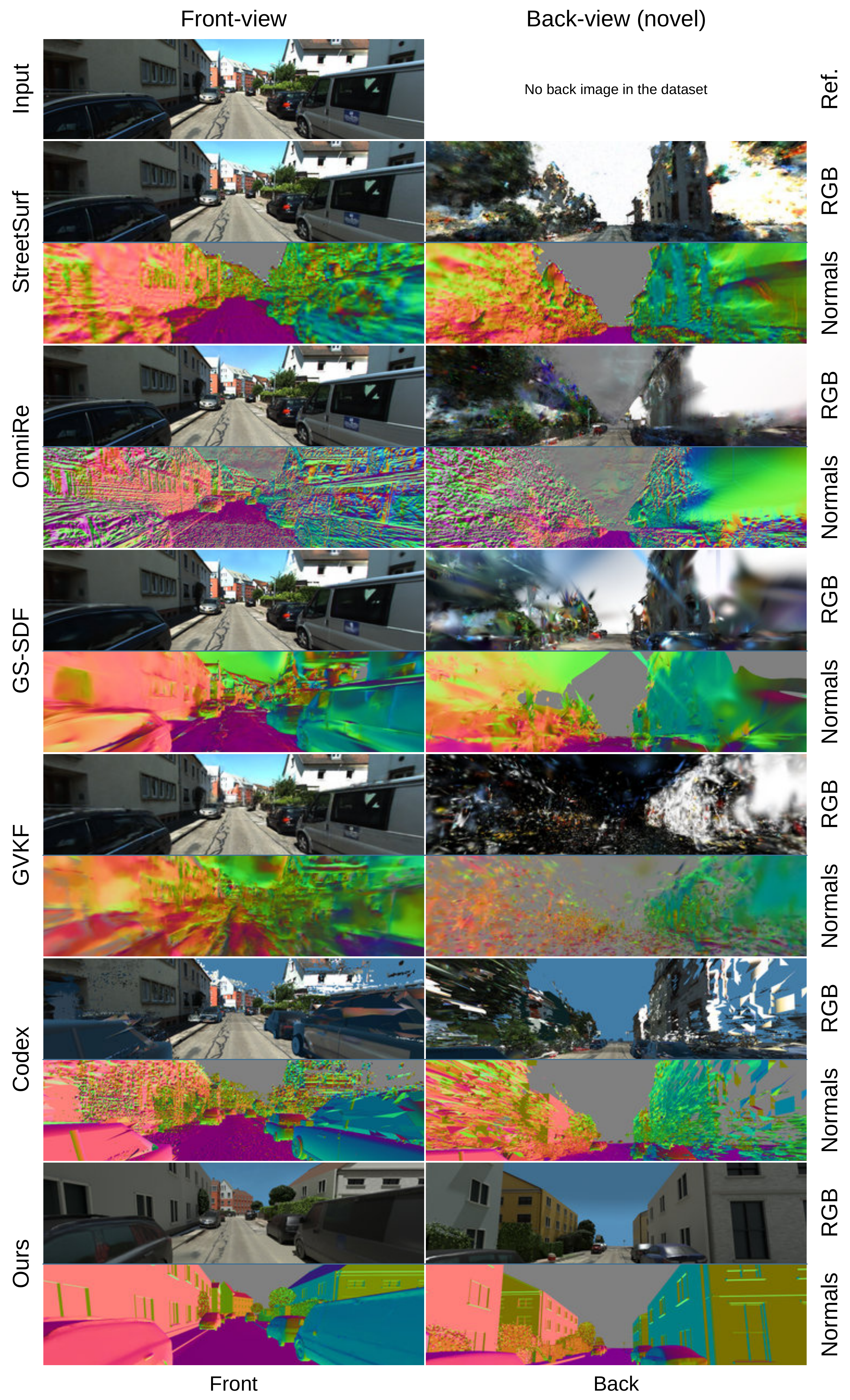}
\vspace{-3mm}
\caption{\textbf{Comparison of reconstructions on KITTI-360.} 
Seq: 0009\_00980\_01092 KITTI-360~\cite{liao2022kitti360}.}
\label{fig:supp:qual_kitti}
\end{figure*}

\begin{figure*}[t]
\centering
\includegraphics[width=0.75\textwidth]{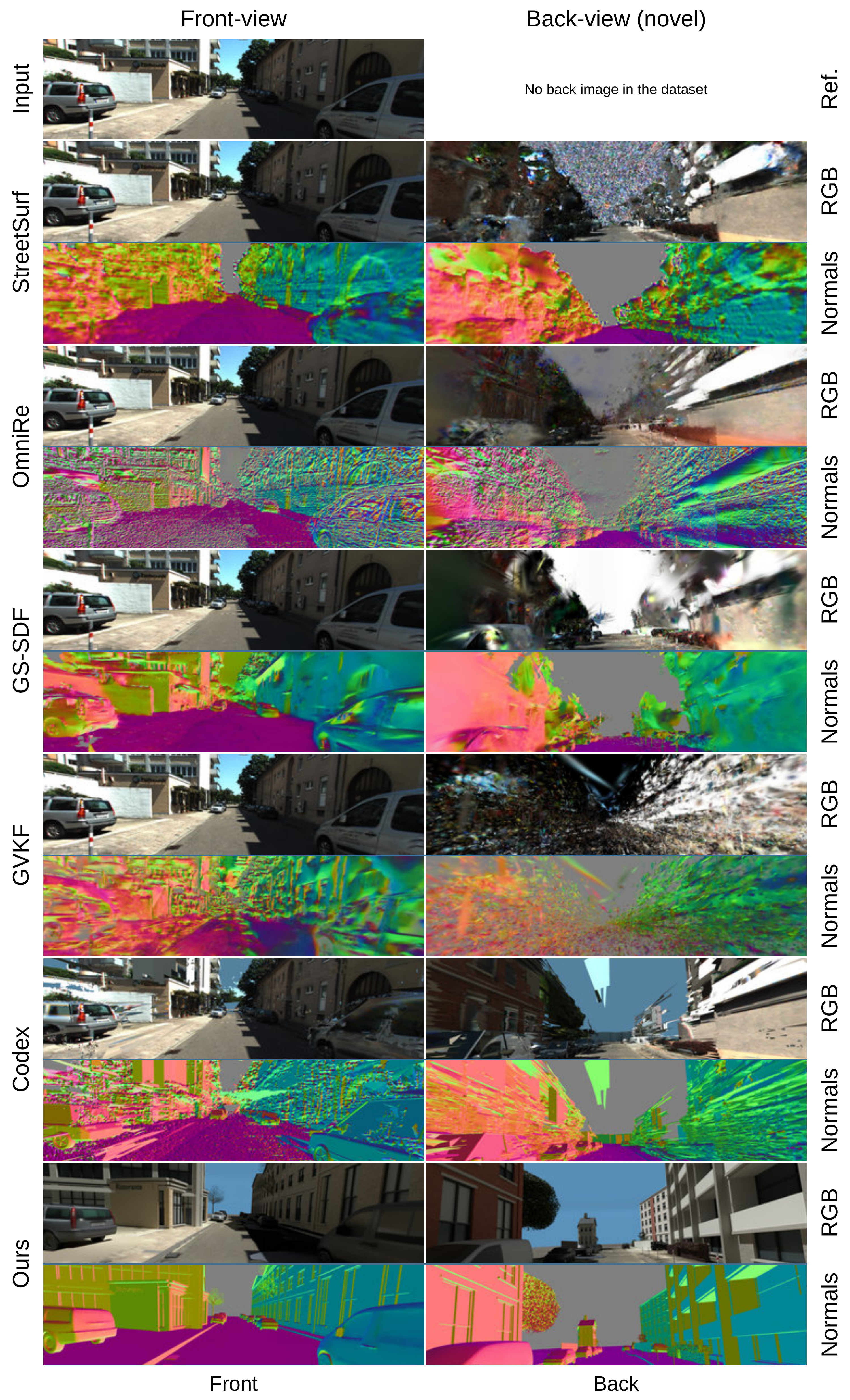}
\vspace{-3mm}
\caption{\textbf{Comparison of reconstructions on KITTI-360.} 
Seq: 0010\_00112\_00166 KITTI-360~\cite{liao2022kitti360}.}
\label{fig:supp:kitti02}
\end{figure*}

\begin{figure*}[t]
\centering
\includegraphics[width=0.95\textwidth]{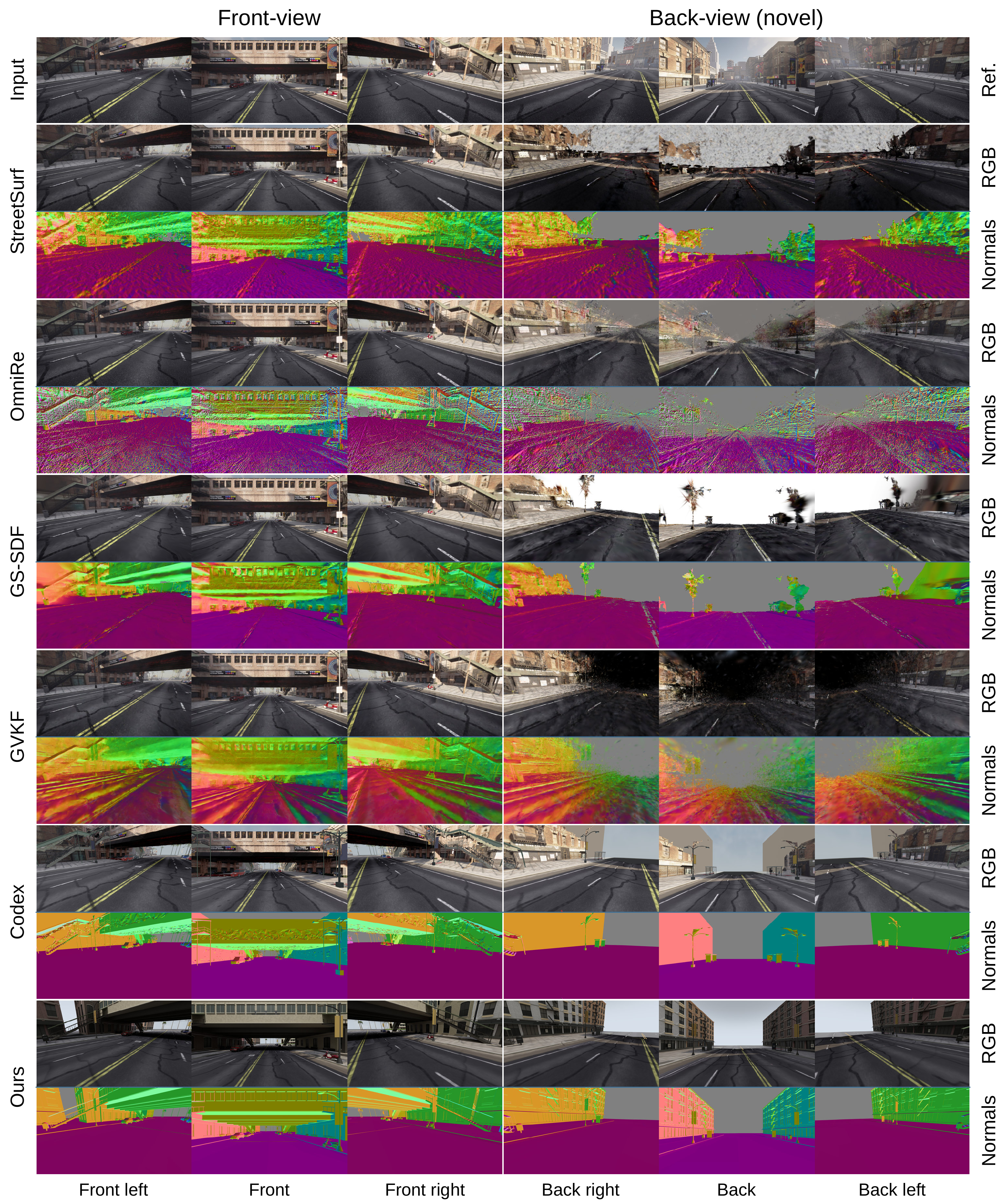}
\vspace{-3mm}
\caption{\textbf{Comparison of reconstructions on SS3DM.} 
Seq: Town10\_200 SS3DM~\cite{hu2024ss3dm}.}
\label{fig:supp:ss3dm_01}
\end{figure*}

\begin{figure*}[t]
\centering
\includegraphics[width=0.95\textwidth]{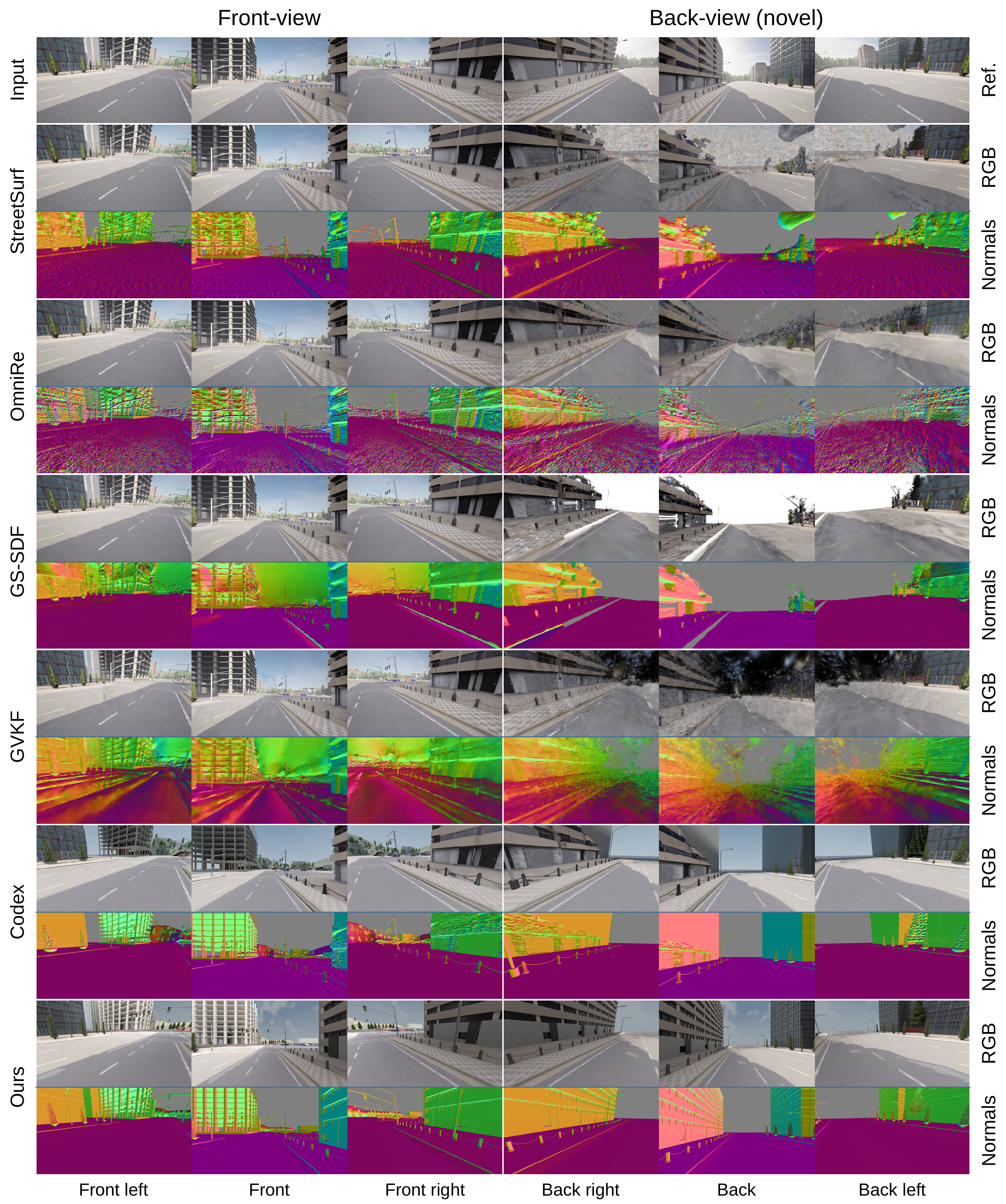}
\vspace{-3mm}
\caption{\textbf{Comparison of reconstructions on SS3DM.} 
Seq: Town05\_150 SS3DM~\cite{hu2024ss3dm}.}
\label{fig:supp:ss3dm_02}
\end{figure*}

\paragraph{Results on KITT-360 and SS3DM}
In \cref{fig:supp:qual_kitti,fig:supp:kitti02,fig:supp:ss3dm_01,fig:supp:ss3dm_02}, we show qualitative results for KITT-360 and SS3DM datasets.


\section{Layout Benchmark}
\label{supp:benchmark}

Neither nuScenes~\cite{caesar2020nuscenes} nor KITTI-360~\cite{liao2022kitti360} provides ground truth for building geometry. We augment both with buildings derived from open government geodata. Each building is an official footprint extruded to a height measured by airborne laser scanning (ALS). 
The height of each building is the difference between its roof and the surrounding ground, both measured by ALS, and buildings with too few or inconsistent measurements are discarded. The buildings are then placed in the dataset's coordinate frame, which only requires a horizontal registration (\ie, in the XY plane parallel to the ground). The two datasets differ in the data sources and in how this registration is obtained.

\begin{figure*}[t]
\centering
\includegraphics[width=0.98\textwidth]{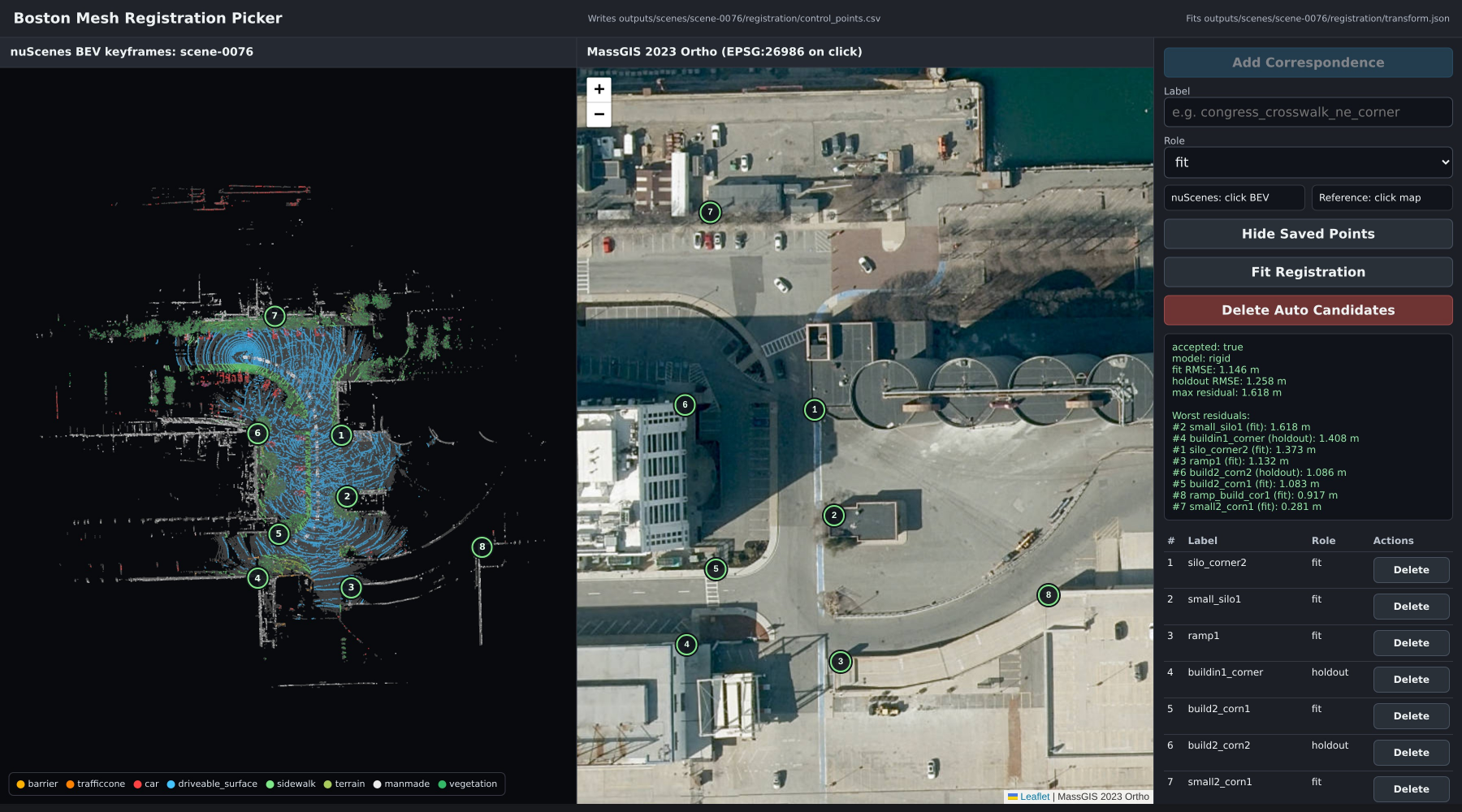}
\vspace{-3mm}
\caption{\textbf{User interface for aligning benchmark data.} We visualize the annotation tool to obtain the data to augment nuScenes~\cite{caesar2020nuscenes} dataset for layout benchmarking.}
\label{fig:supp:bench}
\end{figure*}

\paragraph{nuScenes (Boston Seaport).} Footprints come from the City of Boston building layer~\cite{boston2026buildings}. Heights come from the USGS 3D Elevation Program point cloud~\cite{usgs2021ma3dep}, whose points are classified as ground or building. nuScenes poses are expressed in a local map frame of reference without a geolocalization, so we register it to the projected map coordinates through manually annotated correspondences. In a browser tool, an annotator clicks the same physical feature (building corners, silos, ramps) in a bird's-eye view of the scene's fused nuScenes LiDAR, colored by its semantic labels, and in the MassGIS 2023 orthophoto~\cite{massgis2023ortho}. From these correspondences we fit a 2D rigid transform with RANSAC, and accept it only if the fit and held-out residuals are below fixed thresholds. 
For the reference scene, correspondences (for fitting and held out) give a fit RMSE of \SI{1.15}{m} and a held-out RMSE of \SI{1.26}{m}. 
All Boston scenes share the same map frame, so this transform is reused for the other scenes. Figure~\ref{fig:supp:bench} shows the interface we use to annotate correspondences.

\paragraph{KITTI-360 (Karlsruhe).} Footprints and building models come from the LoD2 3D building models of Baden-W\"urttemberg~\cite{lgl2025lod2}. Heights come from the state's ALS-derived digital surface and terrain models (DOM1/DGM1, \SI{1}{m} grids)~\cite{lgl2022dom1dgm1}.
Unlike nuScenes, KITTI-360 requires no manual annotation. Its world frame is defined from the vehicle's GPS/IMU (OXTS) measurements through a fixed, documented projection. We invert this projection exactly, mapping every pose to latitude and longitude and from there to the 
geodata. The correspondences are therefore obtained automatically, and no transform has to be estimated. This mapping also preserves the small scale distortion of the dataset's projection (0.1--0.2\%), which a rigid transform could not capture. As a check, the recorded GPS fixes agree with the mapped poses to within \SIrange{0.04}{0.28}{m} RMS per clip, and the footprints overlaid on the DOP20 orthophotos~\cite{lgl2024dop20} were inspected visually. 

\paragraph{Accuracy.} We measure the registration against each dataset's own LiDAR, as the median horizontal distance from the footprint walls to the nearest LiDAR wall points. This distance is \SIrange{1.2}{3.3}{m} on nuScenes and \SIrange{0.30}{0.80}{m} on KITTI-360. 
In both datasets, roofs are flat at the measured roof elevation and walls are vertical extrusions. ALS measures roofs and terrain, not facades.




\end{document}